%% file: main.tex
\newif\ifarxiv
\ifdefined\aaaicameraready\arxivfalse\else\arxivtrue\fi
\documentclass[letterpaper]{article}
\PassOptionsToPackage{table}{xcolor}
\usepackage{aaai2027}
\usepackage[hyphens]{url}
\usepackage{graphicx}
\usepackage{natbib}
\usepackage{caption}
\usepackage{amsmath}
\usepackage{amssymb}
\usepackage{booktabs}
\makeatletter\@ifpackageloaded{xcolor}{}{\usepackage{xcolor}}\makeatother
\usepackage{pifont}
\ifarxiv
\usepackage{tikz}
\fi

\newcommand{\cmark}{\textcolor{cmarkgreen}{\ding{51}}}
\newcommand{\xmark}{\textcolor{xmarkgrey}{\ding{55}}}
\newcommand{\pmark}{\textcolor{pmarkamber}{$\sim$}}
\definecolor{cmarkgreen}{HTML}{1B7F4C}
\definecolor{xmarkgrey}{HTML}{5F6368}
\definecolor{pmarkamber}{HTML}{8A5A00}

\newcommand{\anyh}{AnyH}

\title{AnyH: One Action-Chunking Policy for Any Execution Horizon}

\author{
    Guian Fang,
    Hai Ci,
    Mike Zheng Shou\corresponding
}
\affiliations{
    Show Lab, National University of Singapore\\
    guianfang@u.nus.edu
}
\ifarxiv\nocopyright\fi

\ifarxiv
\AddToHookNext{shipout/foreground}{%
  \begin{tikzpicture}[remember picture,overlay]
    \IfFileExists{figures/logo_showlab.png}{%
      \node[anchor=north east,inner sep=0pt] at
        ([xshift=-0.75in,yshift=-0.30in]current page.north east)
        {\includegraphics[height=1.18cm]{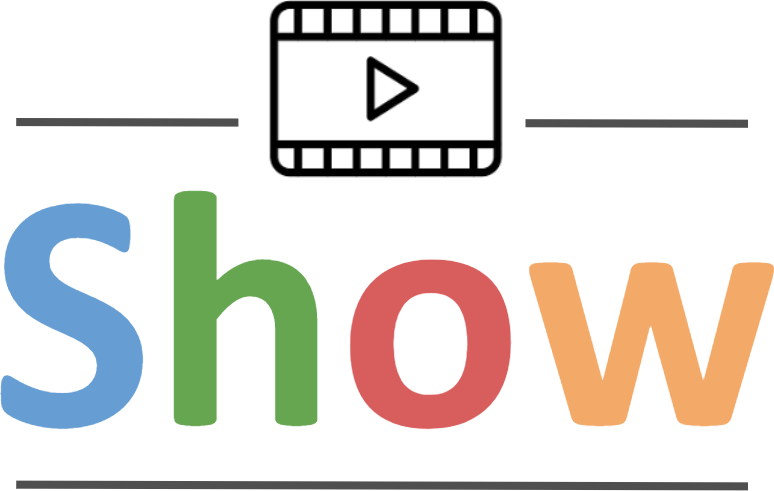}};}{}
  \end{tikzpicture}%
}
\fi

\begin{document}

\maketitle

\begin{abstract}
Modern robot manipulation policies predict action chunks and execute a prefix before replanning. The execution horizon governs a fundamental deployment trade-off: short horizons exhaust their action queue when inference is delayed, whereas long horizons commit to outdated observations as the scene evolves. Existing chunking policies nevertheless fix the execution horizon during training, leaving one model unable to adapt as latency and scene speed change online. We present \textbf{\anyh{}}, a horizon-conditioned policy that turns the execution horizon into an explicit runtime command across the integer range $[2, H_{\max}]$, including off-menu lengths never seen during training. We combine \textbf{horizon-conditioned prefix learning} across a sparse training menu with \textbf{single-pass flow-map generation} that preserves one-step inference at every requested length, and formulate a \textbf{feasible-horizon deployment interface} that separates horizon execution from external horizon selection. Evaluated across three policy backbones (A2A, Consistency Policy, and $\pi_{0.5}$) in simulation and on a physical Franka arm, our method matches or exceeds separately trained per-horizon specialists across all trained horizons while interpolating smoothly to untrained integer requests. Its single-pass generator runs $11$--$12\times$ faster than ten-step flow sampling, eliminates zero-success regimes across varying conveyor speeds and latencies, and completes $59$ of $60$ physical trials under injected inference delays.
\end{abstract}

\ifarxiv
\begin{links}
    \link{Project page}{https://enderfga.cn/AnyH}
    \link{Code}{https://github.com/Enderfga/AnyH}
\end{links}
\fi

\input{sections/introduction}

\input{sections/related_work}

\input{sections/method}

\input{sections/experiments}

\input{sections/discussion_and_limitations}

\input{sections/conclusion}

\begingroup
\small
\bibliography{refs}
\endgroup

\ifarxiv
\clearpage
\setcounter{totalnumber}{12}
\setcounter{dbltopnumber}{12}
\renewcommand{\dbltopfraction}{0.95}
\renewcommand{\dblfloatpagefraction}{0.5}
\appendix
\setcounter{table}{0}
\setcounter{figure}{0}
\renewcommand{\thesection}{\Alph{section}}
\renewcommand{\thetable}{S\arabic{table}}
\renewcommand{\thefigure}{S\arabic{figure}}
\input{appendix}
\fi

\end{document}

%% file: sections/introduction.tex
\section{Introduction}
\label{sec:intro}

In May 2026, Figure AI~\cite{figure2026helixlogistics} livestreamed humanoid robots sorting packages beside a moving conveyor for days at a time. Visuomotor policies deployed in such settings predict a sequence of future actions and execute a prefix before replanning~\cite{act2023,dp2023}. The length of that executed prefix, the \emph{execution horizon}, governs a direct operational trade-off~\cite{bid2025}. A short horizon replans frequently, yet requires the next chunk to arrive before the current queue empties, so inference latency causes the arm to pause mid-motion. A long horizon covers that round-trip delay at the cost of open-loop commitment, continuing to execute actions planned from an observation that a moving scene has already invalidated. Both inference delay and scene speed are properties of the deployment environment, yet standard policies bake a single execution horizon into the weights at training time.

\begin{figure}[t]
\centering
\includegraphics[width=\columnwidth]{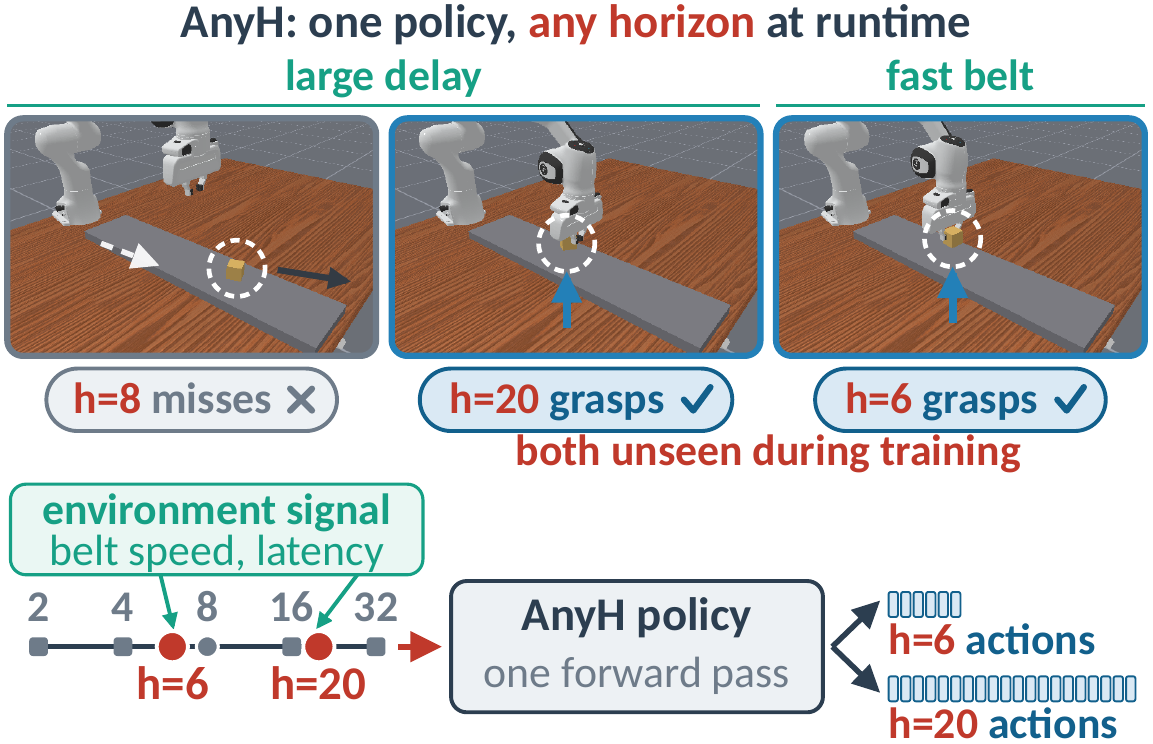}
\caption{\textbf{Runtime horizon control under delay and motion.} Under high latency, fixed $h{=}8$ stalls while $h{=}20$ grasps; on a fast belt, $h{=}6$ grasps before drift. One model serves both untrained integer horizons at runtime.}
\label{fig:teaser}
\end{figure}

Existing methods work around a fixed training horizon through post-hoc rules, asynchronous smoothing, or multi-model banks, and each leaves a gap at deployment. Observation-side selectors truncate a fixed-length prediction when motion slows~\cite{pace2026} or when consecutive chunks disagree~\cite{sgac2025}, leaving the actions before the cut unconditioned on the chosen length; in our controlled evaluations, none significantly exceeds the best fixed horizon. Real-time execution wrappers keep the generator fixed and smooth transitions asynchronously or condition on measured delay~\cite{rtc2025,dadp2025}, which prevents stalls only while the fixed horizon remains responsive enough for the scene. Training a separate specialist per horizon or routing a discrete mixture of heads~\cite{moh2025} multiplies training or architectural cost while still restricting deployment to a preset menu of lengths. Table~\ref{tab:capability} compares these mechanisms along six deployment criteria.

\input{tables/capability_comparison}

To make a single policy serve variable deployment constraints directly, we treat the execution horizon as an explicit runtime command. We present \textbf{\anyh{}}, a horizon-conditioned action-chunking framework built on three complementary designs. First, \textbf{horizon-conditioned prefix learning} feeds the requested integer $h \in [2, H_{\max}]$ into the policy through a continuous \emph{horizon dial} and supervises random-horizon prefixes of the same demonstrations, enabling one set of weights to generate horizon-specific actions across both trained menu lengths and intermediate off-menu integers. Second, \textbf{single-pass flow-map generation} adapts average-velocity transport~\cite{meanflow2025} with horizon-scaled displacement so that every commanded chunk requires one network evaluation ($1$-NFE), preserving an $11$--$12\times$ inference speedup over ten-step flow integration and keeping short, reactive horizons above the latency floor. Third, a \textbf{feasible-horizon deployment formulation} separates policy execution from controller selection: inference latency imposes a stall-free lower bound and scene dynamics impose a responsiveness upper bound, clarifying when a single fixed horizon suffices and allowing an external controller to command condition-specific integer horizons during online execution.

Across three policy backbones (A2A~\cite{a2a2026}, Consistency Policy~\cite{cp2024}, and $\pi_{0.5}$~\cite{pi052025}), simulated benchmarks, and physical Franka evaluations, one model matches or surpasses separately trained per-horizon specialists across all trained lengths and interpolates smoothly across untrained integer horizons. Under matched leave-one-cell-out control on a twelve-condition moving conveyor, serving off-menu integers from one model outperforms a four-model specialist bank and eliminates zero-success cells, while on physical hardware the latency dial completes $59$ of $60$ trials where fixed horizons stall or overshoot. Our main contributions are as follows:
\begin{itemize}
    \item \textbf{Horizon-Conditioned Chunking Policy.} We treat the execution horizon as a runtime input over $[2, H_{\max}]$, enabling one policy to generate horizon-specific trajectories at menu and off-menu horizons.
    \item \textbf{Complementary Conditioning and Single-Pass Transport.} We pair random-horizon prefix supervision with a continuous horizon dial and horizon-scaled single-pass flow-map generation, isolating each component's contribution across three policy families.
    \item \textbf{Feasible-Horizon Deployment Interface.} We characterize how inference delay and scene dynamics bound executable horizons, decouple execution from external selection, and show why observation-only selectors plateau during deterministic one-step chunk generation.
    \item \textbf{Cross-Backbone and Physical Validation.} We instantiate our framework on A2A, Consistency Policy, and $\pi_{0.5}$, achieving multi-seed gains over specialists, smooth off-menu interpolation, matched-controller conveyor wins, and $59$ of $60$ physical-robot completions.
\end{itemize}

%% file: tables/capability_comparison.tex
\begin{table*}[t]
\centering
{\small\setlength{\tabcolsep}{4.2pt}\renewcommand{\arraystretch}{1.08}
\begin{tabular}{lcccccc}
\toprule
\textbf{Method} & \textbf{Native $h$} & \textbf{Off-Menu} & \textbf{Ext.\ Signal} & \textbf{Single Pass} & \textbf{Single Net} & \textbf{$\geq 2$ Backbones} \\
\midrule
PACE~\cite{pace2026}      & \xmark & \pmark & \xmark & \xmark & \cmark & \xmark \\
SG-AC~\cite{sgac2025}     & \xmark & \pmark & \xmark & \xmark & \cmark & \cmark \\
AAC~\cite{aac2026}        & \xmark & \pmark & \xmark & \xmark & \cmark & \cmark \\
DVAC~\cite{dvac2026}      & \xmark & \pmark & \xmark & \xmark & \cmark & \xmark \\
FFDC~\cite{ffdc2026}      & \xmark & \pmark & \xmark & \xmark & \pmark & \xmark \\
A3~\cite{a32026}          & \xmark & \pmark & \xmark & \xmark & \cmark & \xmark \\
RTC~\cite{rtc2025}        & \xmark & \pmark & \pmark & \xmark & \cmark & \xmark \\
MoH~\cite{moh2025}        & \xmark & \xmark & \xmark & \xmark & \pmark & \cmark \\
AHA-WAM~\cite{ahawam2026} & \xmark & \xmark & \xmark & \xmark & \pmark & \xmark \\
\midrule
\rowcolor{black!5}
\textbf{Ours (\anyh{})}   & \cmark & \cmark & \cmark & \cmark & \cmark & \cmark \\
\bottomrule
\end{tabular}}
\caption{\textbf{Comparison of action-chunking horizon mechanisms.} \emph{Native $h$}: $h$ conditions the generator. \emph{Off-Menu}: executes untrained integers in $[2,H_{\max}]$. \emph{Single Net}: no multi-model bank or routed expert heads (\pmark: partial, such as cutting a fixed-$H$ chunk or routing shared heads).}
\label{tab:capability}
\end{table*}

%% file: sections/related_work.tex
\section{Related Work}
\label{sec:related}

\noindent\textbf{Adaptive Horizon Selection and Multi-Horizon Mixtures.}
Selecting how long an agent commits to a course of action originates in reinforcement learning through temporal options and dynamic action repetition~\cite{sutton1999options,lakshminarayanan2017dar,sharma2017figar}, where the agent chooses an option duration or repeat count online. In visuomotor action chunking, most adaptive rules infer an execution length from observations or internal prediction statistics: PACE~\cite{pace2026} cuts chunks at velocity valleys, SG-AC~\cite{sgac2025} replans upon consecutive-chunk disagreement, AAC~\cite{aac2026} thresholds action entropy, DVAC~\cite{dvac2026} monitors denoising variance, FFDC~\cite{ffdc2026} queries a world-model verifier, A3~\cite{a32026} measures multi-sample consensus, and BID~\cite{bid2025} resamples candidate trajectories. A second family maintains multiple preset lengths architecturally, as MoH~\cite{moh2025} routes among horizon-specific heads and AHA-WAM~\cite{ahawam2026} couples dual-frequency modules. Sampling-spread rules rely on stochastic channels absent from deterministic single-pass policies, and post-hoc cutting leaves the actions prior to the cut invariant to the chosen horizon. \anyh{} instead makes the horizon \textbf{\textit{an explicit generator input}} over $[2, H_{\max}]$, commanded from measurable deployment signals (Table~\ref{tab:capability}).

\noindent\textbf{Single-Pass Chunk Generators and Visuomotor Backbones.}
Action-chunking policies span autoregressive or tokenized transformers~\cite{act2023,shafiullah2022bet,lee2024vqbet} and iterative diffusion or flow-matching models~\cite{ho2020ddpm,lipman2023flowmatching,liu2023rectified,janner2022diffuser,dp2023,a2a2026}, which also serve as action heads in generalist vision-language-action (VLA) architectures~\cite{rt22023,octo2024,kim2024openvla,pi02024,pi052025,gr00t2025}. To eliminate multi-step sampling overhead, consistency distillation~\cite{salimans2022progressive,song2023consistency} compresses diffusion policies into one-step generators at a fixed horizon~\cite{cp2024,onedp2024}, shortcut and average-velocity objectives learn single-step flow maps directly~\cite{frans2025shortcut,meanflow2025}, flow-map distillation supports variable denoising step budgets~\cite{anyflow2026}, and AdaFlow~\cite{adaflow2024} varies integration steps per state. Whereas those works flex inference compute at a fixed chunk length, our method flexes \textbf{\textit{the execution horizon}} while preserving single-pass inference across horizons.

\noindent\textbf{Asynchronous and Latency-Aware Execution.}
Real-time execution protocols address inference delay while holding the trained chunk length fixed: RTC~\cite{rtc2025} inpaints chunk continuations asynchronously across multiple denoising steps while adjusting the executed prefix to measured delay, REMAC~\cite{remac2026} smooths asynchronous transitions under variable latency, and DA-DP~\cite{dadp2025} conditions a fixed-horizon policy on delay. Because all three generate chunks trained for a single horizon, they remain bounded by that horizon's open-loop commitment in fast scenes; our method conditions chunk generation directly on the requested horizon and composes cleanly with asynchronous execution protocols.

%% file: sections/method.tex
\section{\anyh{}: Horizon-Conditioned Chunking}
\label{sec:method}

\begin{figure*}[t]
\centering
\includegraphics[width=0.96\textwidth]{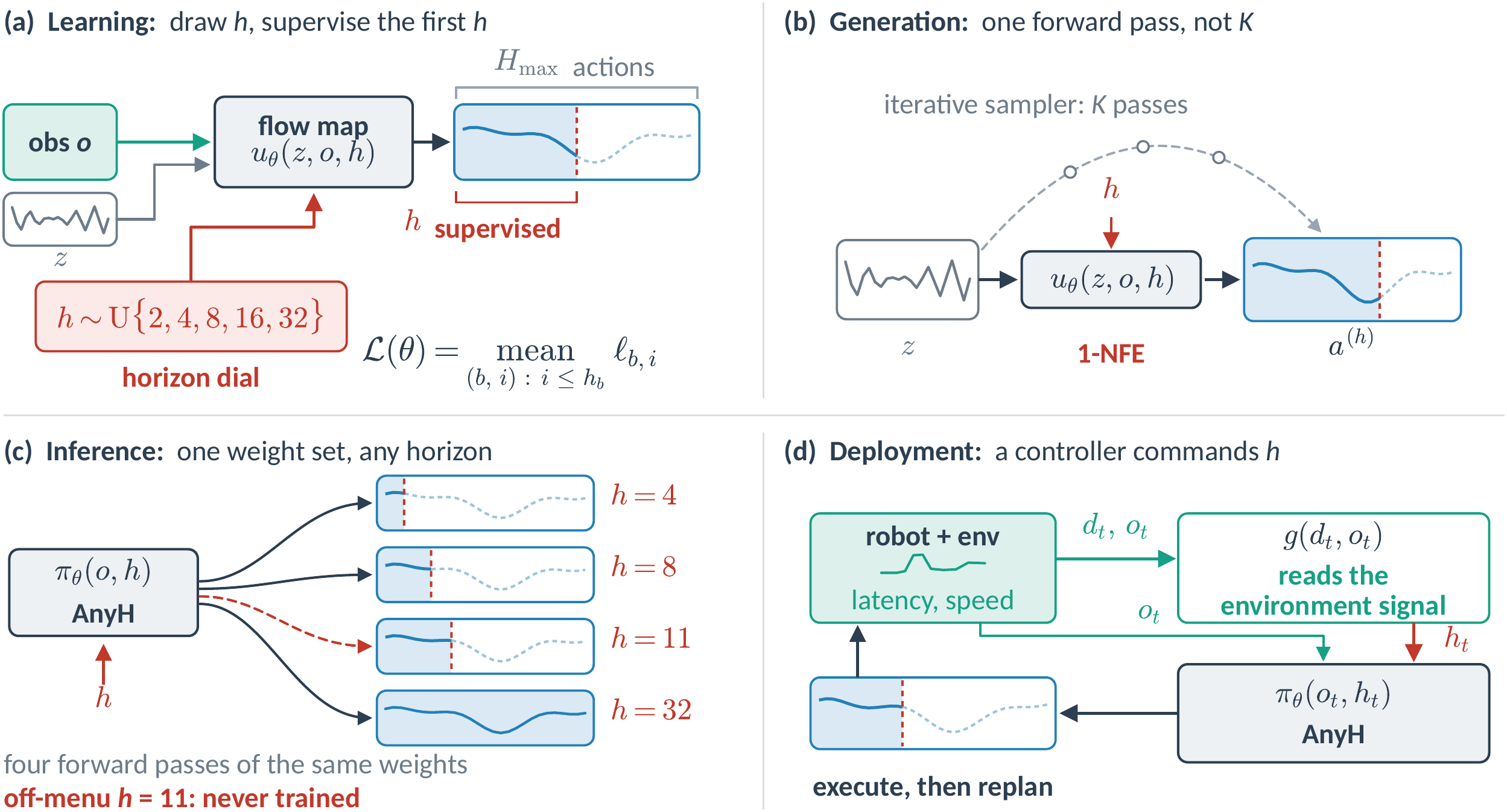}
\caption{\textbf{Overview of the AnyH framework.} Red marks the horizon $h$; shaded regions mark supervised or executed prefixes. (a)~A sampled menu horizon $h$ conditions the policy and masks the loss to $h$ actions. (b)~A flow map generates each chunk in one pass ($1$-NFE). (c)~One weight set serves $[2,H_{\max}]$, including untrained $h{=}11$. (d)~An external controller maps latency and scene speed to $h_t$.}
\label{fig:method}
\end{figure*}

\anyh{} turns the execution horizon of an action-chunking policy from a training-time hyperparameter into an explicit runtime command over $[2, H_{\max}]$. In this section, we introduce horizon-conditioned chunk generation, the latent single-pass flow-map parameterization, and random-horizon prefix learning (Sec.~\ref{sec:dial}), formulate the deployment interface relating inference latency and scene dynamics to feasible horizons (Sec.~\ref{sec:floor}), and detail how the framework instantiates across three visuomotor backbones (Sec.~\ref{sec:backbone}).

\subsection{Learning a Horizon-Conditioned Policy}
\label{sec:flowmap}
\label{sec:dial}

\noindent\textbf{Horizon-Conditioned Chunk Generation.}
Post-hoc truncation generates a single $H_{\max}$-step sequence and executes only its first $h$ steps, forcing one trajectory prediction to serve both short reactive corrections and long open-loop commitments. To let the predicted trajectory adapt to the intended commitment window, \anyh{} conditions chunk generation directly on $h$ (Fig.~\ref{fig:method}(a,c)). Although the network outputs a fixed-width tensor $\hat{a}^{(h)}_{1:H_{\max}}$ for batched computation, only the prefix $\hat{a}^{(h)}_{1:h}$ is supervised during training and executed at deployment; positions beyond $h$ receive no supervision and are discarded. When multiple candidate horizons are queried from the same state, they share the same observation $o$ and source representation $z$, so any difference in $\hat{a}^{(h)}_{1:h}$ arises solely from $h$. Because $h$ enters as an input variable, consecutive replans within a single episode can command different integer horizons in $[2, H_{\max}]$ with \textbf{\textit{one set of weights}}.

\noindent\textbf{Single-Pass Latent Flow Map and Horizon Dial.}
Iterative flow-matching policies integrate a velocity field across $K$ network evaluations, which multiplies inference latency and raises the shortest stall-free horizon. Building on A2A~\cite{a2a2026}, which maps a latent encoding of the proprioceptive history, $z = E_{\mathrm{hist}}(o_{\mathrm{hist}})$, to the latent of the future action chunk in a learned action-autoencoder space, we replace multi-step integration with a \textbf{\textit{horizon-conditioned single-pass flow map}} inspired by average-velocity transport~\cite{meanflow2025} (Fig.~\ref{fig:method}(b)). Given the deterministic source latent $z$, observation condition $o$, and requested horizon $h \in [2, H_{\max}]$, the generator predicts the target latent $z_h$ and decodes the full action chunk in a single network pass:
\begin{equation}
z_h = z + \frac{h}{H_{\max}} u_\theta(z, o, h),
\qquad
\hat{a}^{(h)}_{1:H_{\max}} = D_\theta(z_h, h),
\label{eq:flowmap}
\end{equation}
where $u_\theta$ is the flow network and $D_\theta$ is the action decoder. The scalar \emph{horizon dial} normalizes the command to $\bar{h} = h / H_{\max} \in [2/H_{\max}, 1]$, embeds $\bar{h}$ through sinusoidal features followed by a multilayer perceptron, and injects the resulting vector into the conditioning pathways of the target encoder $E_{\mathrm{fut}}$, the flow network $u_\theta$, and the decoder $D_\theta$. Multiplying $u_\theta$ by $h/H_{\max}$ treats $\bar{h}$ as an effective transport step from the history encoding $z$; we adopt this scaling as an empirical parameterization choice whose contribution is isolated directly by ablation. We set $H_{\max}=32$ throughout.

\noindent\textbf{Random-Horizon Prefix Supervision.}
Training separate policies per horizon multiplies training compute and leaves intermediate lengths unaddressed. Instead, for each training sample $(o, a_{1:H_{\max}})$, we draw a target horizon uniformly from a sparse five-point training \emph{menu},
\begin{equation}
h \sim \mathcal{U}(\mathcal{H}_{\mathrm{train}}),
\qquad
\mathcal{H}_{\mathrm{train}} = \{2, 4, 8, 16, 32\}.
\label{eq:menu}
\end{equation}
To make the supervision target itself horizon-specific, the future encoder maps the zero-padded $h$-step demonstration prefix $a^{\mathrm{pad}}_{1:h}$ and horizon $h$ to a target latent $e_h = E_{\mathrm{fut}}(a^{\mathrm{pad}}_{1:h}, h)$. Because $(z, e_h)$ forms a paired history-to-future transition, the average velocity over $[0, h/H_{\max}]$ is determined in closed form as $(H_{\max}/h)(e_h - z)$, requiring no Jacobian-vector-product MeanFlow term. Combining latent regression with masked action reconstruction yields
\begin{equation}
\mathcal{L}(\theta) = \lambda_{z}\,\mathrm{MSE}(z_h, e_h)
+ \lambda_{\mathrm{rec}}\bigl(\ell_{\mathcal{M}}(\hat{a}^{(h)}) + \ell_{\mathcal{M}}(\tilde{a}^{(h)})\bigr),
\label{eq:objective}
\end{equation}
where $\tilde{a}^{(h)} = D_\theta(e_h, h)$ is the autoencoder reconstruction and $\ell_{\mathcal{M}}$ is the mean absolute error over the supervised entries $\mathcal{M} = \{(b, i) : i \le h_b\}$ of a minibatch, with $\lambda_{\mathrm{rec}} = 0.5$ and $\lambda_{z} = 2$ (A2A's objective contains the endpoint regression twice, as its flow loss and as its one-step consistency loss, which coincide for a single-pass map). Averaging over supervised entries keeps the reconstruction scale independent of the sampled horizons, while conditioning $e_h$ and restricting reconstruction to $i \le h$ concentrates model capacity on the commanded prefix. At inference time, the continuous embedding of $\bar{h}$ allows the policy to interpolate to \textbf{\textit{off-menu integer horizons}} $h \in [2, H_{\max}] \setminus \mathcal{H}_{\mathrm{train}}$.

\subsection{Feasible-Horizon Deployment Interface}
\label{sec:floor}

\noindent\textbf{Decoupling Execution from Selection.}
Making horizons executable and deciding which horizon to command require distinct information: the policy maps observations to actions, whereas feasibility depends on system delay and scene speed. We formalize this separation as
\begin{equation}
h_t = g(d_t, o_t),
\qquad
\hat{a}^{(h_t)}_{1:h_t} = \pi_\theta(o_t, h_t),
\label{eq:deployment_interface}
\end{equation}
where $d_t$ denotes measurable deployment variables such as inference latency $L$ and scene speed $v$, and $g$ is an external controller (Fig.~\ref{fig:method}(d)). Because $\pi_\theta$ answers any integer $h_t \in [2, H_{\max}]$, controller design and generator addressability can be varied and evaluated independently.

\noindent\textbf{Stall-Free Floor and Responsiveness Ceiling.}
Under the asynchronous real-time chunking protocol of RTC~\cite{rtc2025}, the client requests a new chunk when at most $L$ actions remain in the queue; the prediction arrives $L$ control steps later and skips its first $L$ stale actions, leaving $h - L$ fresh actions. Covering the next $L$-step inference wait without emptying the queue requires $h - L \ge L$. Adding a discrete safety margin $m=2$ and rounding up to an integer gives the \textbf{\textit{stall-free latency floor}}
\begin{equation}
h_{\min}(L) = \lceil 2L + m \rceil.
\label{eq:latency_floor}
\end{equation}
Generator efficiency enters Eq.~\ref{eq:latency_floor} directly: if a policy requires $K$ forward passes of $\tau$ control steps each, then $L \ge K\tau$ and $h_{\min}(L) \ge \lceil 2K\tau + m \rceil$, ruling out short horizons. Single-pass generation ($K{=}1$) holds $L$ near its hardware minimum so reactive horizons remain stall-free.

Conversely, rapid scene motion penalizes long open-loop commitments. Writing $v$ for the rate of scene change, let $h_{\max}(v)$ denote the task-dependent responsiveness ceiling, defined empirically as the longest horizon that sustains task success at speed $v$. A deployment condition $d=(L,v)$ admits a stall-free, responsive horizon when
\begin{equation}
h_{\min}(L) \le h \le h_{\max}(v),
\label{eq:feasible}
\end{equation}
and a single fixed horizon satisfies a family of conditions $\mathcal{D}$ simultaneously only when their intervals intersect:
\begin{equation}
\max_{d \in \mathcal{D}} h_{\min}(L_d) \le \min_{d \in \mathcal{D}} h_{\max}(v_d).
\label{eq:fixed_feasibility}
\end{equation}
When Eq.~\ref{eq:fixed_feasibility} fails across $\mathcal{D}$, any fixed horizon either stalls at high latency or over-commits in fast scenes. Moreover, Eq.~\ref{eq:latency_floor} is a stall-free timing bound rather than a hard success threshold: under simultaneous high latency and high scene speed, a controller can intentionally request $h < h_{\min}(L)$, accepting a brief hold per replan for fresher observations.

We evaluate two external controllers under this interface. The \emph{latency-only dial} $g(L) = \mathrm{clip}_{[2, H_{\max}]}(\lceil 2L + m \rceil)$ requires \textbf{\textit{zero task-outcome labels}}, reading measured delay $L$ alone. When a scene-speed signal $v$ and offline calibration rollouts are available, a \emph{two-signal affine controller} $g(L,v) = \mathrm{clip}_{[2, H_{\max}]}(\mathrm{round}(\alpha L + \beta v + \gamma))$ fits $(\alpha,\beta,\gamma)$ by least squares to per-condition optimal horizons, trading stall margin against responsiveness across operating regimes.

\subsection{Instantiation Across Policy Backbones}
\label{sec:backbone}

Extending \anyh{} to a visuomotor backbone requires only a scalar conditioning pathway for $\bar{h}$ and a position-wise loss masked to the $h$-step prefix. On \textbf{A2A}~\cite{a2a2026}, we apply the latent flow map and three-module horizon conditioning of Eq.~\ref{eq:flowmap}--\ref{eq:objective}. On \textbf{Consistency Policy (CP)}~\cite{cp2024}, which generates action chunks directly in action space via one-step consistency distillation from a multi-step teacher, we retain its native single-pass distillation parameterization without $h/H_{\max}$ velocity scaling, inject the continuous $\bar{h}$ embedding into its diffusion-step conditioning pathway, and mask the consistency loss to the first $h$ actions. On \textbf{$\pi_{0.5}$}~\cite{pi052025}, a generalist VLA model with an action-space flow-matching head, we replace multi-step head integration with the horizon-scaled average-velocity map $a^{(h)} = z + (h/H_{\max})u_\theta(z, o, h)$ ($z \sim \mathcal{N}(0,I)$) and inject $\bar{h}$ into the action-head modulation, keeping the vision-language backbone and demonstration pipeline unchanged. Together, these three instantiations span both latent-space and action-space chunking across direct average-velocity training and consistency distillation within one unified recipe.

%% file: sections/experiments.tex
\section{Experiments}
\label{sec:experiments}

We outline our benchmarks and evaluation protocol (Sec.~\ref{sec:setup}), evaluate horizon coverage, off-menu interpolation, and cross-backbone transfer (Sec.~\ref{sec:noharm}), test condition-aware deployment on physical hardware and a moving conveyor (Sec.~\ref{sec:realrobot}), analyze observation-only selectors (Sec.~\ref{sec:selectors}), and isolate each design component through controlled ablations (Sec.~\ref{sec:ablation}). Implementation details, per-seed breakdowns, and extended diagnostics appear in Appendices~\ref{app:impl}--\ref{app:ablation}.

\subsection{Experimental Setup}
\label{sec:setup}

\noindent\textbf{Backbones and Tasks.}
We evaluate all three instantiations from Sec.~\ref{sec:backbone}: A2A, Consistency Policy (CP), and $\pi_{0.5}$. Simulated evaluations span four robomimic~\cite{robomimic2021} manipulation tasks (Lift, Can, Square, and bimanual Transport, plus ToolHang in selector diagnostics), Push-T~\cite{florence2022ibc,dp2023}, three bimanual RoboTwin~2.0~\cite{robotwin2025} tasks (one per PACE difficulty tier, selected prior to evaluation), and a ManiSkill~\cite{maniskill2024} moving-conveyor grasping benchmark. On the conveyor, exhausting the action queue causes the arm to hold its last joint position while the belt continues carrying the parcel; an episode fails when the parcel leaves the reachable workspace ungrasped. Physical experiments run at $15$\,Hz on a Franka arm with front and wrist cameras across eight manipulation tasks spanning four skill families.

\noindent\textbf{Evaluation Protocol.}
All simulated tables report task success rate over $N{=}300$ rollouts per cell from a fixed initial-state bank shared across methods and horizons, except Push-T, which reports target-area coverage in $[0,1]$. At $N{=}300$, the two-sided 95\% Wilson score half-width~\cite{wilson1927} is at most $\pm.057$ ($\pm.034$ near $.90$). Per-horizon specialists use the identical architecture, demonstration set, training epochs, and checkpoint rule as our model, trained separately for each horizon $h \in \{2,4,8,16,32\}$. On Square, both the five-model specialist bank and our policy are trained across three random seeds ($42, 43, 44$), while single-seed sweeps and controlled ablations evaluate reference seed~$42$.

\subsection{Horizon Coverage and Backbone Transfer}
\label{sec:noharm}
\label{sec:offmenu}
\label{sec:universality}

\input{tables/specialist_bank}
\input{tables/best_horizon_coverage}

\noindent\textbf{Replacing the Specialist Bank.}
Table~\ref{tab:noharm} tests whether serving the full horizon menu from a single model incurs a performance tax relative to per-horizon specialists on Square. Across three seeds, our single policy \textbf{\textit{outperforms the specialist bank at every menu horizon}}, exceeding the corresponding specialist in all $15$ seed-matched cells (per-seed values in Table~\ref{stab:seeds}). Whereas separately trained specialists collapse at short horizons ($.017$ at $h{=}2$, $.278$ at $h{=}4$) and degrade from open-loop drift at $h{=}32$ ($.423$), shared prefix training regularizes the representation across lengths, lifting $h{=}2, 4, 32$ by $+.386, +.341, +.397$ and improving the peak $h{=}8$ horizon from $.846$ to $.892$. Truncating the $h{=}32$ specialist fails completely at $h \le 4$ ($.000$), confirming that short execution requires horizon-specific trajectories. Table~\ref{tab:coverage} complements this controlled comparison by benchmarking our best menu horizon against standard $h{=}8$ Diffusion Policy and Consistency Policy baselines across five tasks: one addressable model matches or surpasses both on four of five tasks, trailing CP on resolution-confounded Transport.

\begin{figure}[t]
\centering
\includegraphics[width=\columnwidth]{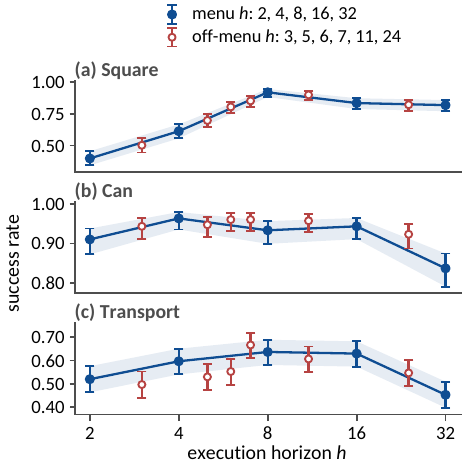}
\caption{\textbf{Interpolation across untrained execution horizons.} Success rate across five menu and six off-menu integers ($N{=}300$, 95\% Wilson intervals; band interpolates menu intervals). Every off-menu interval overlaps the trained band.}
\label{fig:offmenu}
\end{figure}

\noindent\textbf{Interpolation to Untrained Horizons.}
Figure~\ref{fig:offmenu} evaluates a single A2A-based model across eleven integer horizons per task on Square, Can, and Transport: five menu horizons $\{2,4,8,16,32\}$ and six untrained off-menu integers $\{3,5,6,7,11,24\}$. Across all $18$ off-menu cells, success varies smoothly with $h$ and every 95\% Wilson interval overlaps the band spanned by its two adjacent trained horizons, showing \textbf{\textit{sawtooth-free interpolation}} inside $[2, 32]$. Transport peaks at an interior untrained horizon ($h{=}7$) and drops toward both endpoints, illustrating a multi-stage regime where neither endpoint horizon is optimal.

\input{tables/cross_backbone}

\noindent\textbf{Transfer Across Backbones and Inference Speed.}
Table~\ref{tab:crossbackbone} evaluates \anyh{}-CP and \anyh{}-$\pi_{0.5}$ against separately trained fixed-horizon baselines. On CP, one addressable policy surpasses the best fixed model across all Push-T horizons (reaching $.877$ off-menu versus $.750$ best fixed) and stays within $.007$ on Square and Lift. On $\pi_{0.5}$, our single-pass VLA head matches or exceeds the best fixed checkpoint on all three RoboTwin~2.0 tasks, reaching $.987$ off-menu on Grab Roller and $.883$ on Stack Bowls. Because the horizon dial adds only a lightweight scalar embedding without extra forward passes, chunk generation remains strictly $1$-NFE across all horizons, running \textbf{\textit{$11$--$12\times$ faster}} than the $10$-NFE iterative flow baseline and keeping short reactive horizons stall-free during real-time closed-loop control.

\subsection{Condition-Aware Deployment}
\label{sec:realrobot}
\label{sec:conveyor}

\input{tables/hardware_latency}

\noindent\textbf{Physical-Robot Latency Adaptation.}
We evaluate physical execution on a $15$\,Hz Franka arm in a static pick-and-place scene under injected constant inference delays $\tau \in \{0.2, 0.5, 1.0\}$\,s, corresponding to $L \in \{3, 7.5, 15\}$ control steps and stall-free floors $h_{\min} = \lceil 2L + m \rceil \in \{8, 17, 32\}$ ($20$ trials per cell; Table~\ref{tab:realrobot}). Separately trained fixed $h{=}8$ and $h{=}16$ specialists succeed when $h \ge 2L$ ($20/20$ and $19/20$ at $\tau{=}0.2$\,s) and collapse once the round-trip delay $2L$ exceeds their horizon ($0/20$ and $2/20$ at $\tau{=}1.0$\,s). Conversely, a separately trained fixed $h{=}32$ specialist covers every latency floor without stalling ($51/60$ overall), yet drops to $16/20$ at $\tau{=}0.2$\,s because its $2.1$\,s open-loop commitment overshoots the grasp target. Reading $L$ online without outcome labels, our latency dial commands $h{=}8, 17, 32$ across the three settings and completes \textbf{\textit{$59$ of $60$ trials}}, matching the agile $h{=}8$ specialist at low delay while sustaining $19/20$ at $1.0$\,s delay (qualitative eight-task rollouts in Fig.~\ref{fig:realrobot_montage}).

\input{tables/conveyor_deployment}

\noindent\textbf{Moving-Conveyor Envelope.}
To test simultaneous latency and scene-speed variation, we cross four constant belt speeds ($v \in \{0.05, 0.07, 0.09, 0.11\}$\,m/s) with three injected latencies ($L \in \{0, 4, 8\}$ steps) under RTC-style asynchronous execution ($12$ cells, $N{=}300$ per cell; Table~\ref{tab:conveyor}). Every fixed horizon suffers at least one zero-success cell ($1$ to $8$ on our model; $1$ on the best $h{=}16$ specialist at $.190$ mean success). The label-free latency floor $g(L)$ requests $h \in \{2, 10, 18\}$; because it ignores belt speed, native execution scores $.175$ ($2$ zero cells), whereas rounding $g(L)$ onto menu horizons reaches $.205$ on our model and $.178$ on the four-model specialist bank. When calibration outcomes from the other eleven cells are available, the leave-one-cell-out (LOOCV) affine controller $g_{-c}(L,v)$ shortens the horizon as belt speed rises (full-grid fit $2L - 70v + 5.5$, issuing off-menu integers in $8$ of $12$ cells and trading $1$--$4$ hold steps on fast belts for fresher observations). Driven by the \textbf{\textit{identical LOOCV controller}}, one \anyh{} policy serving exact off-menu requests reaches $.240$ mean success with \textbf{\textit{zero failed cells}}, outperforming the four-model specialist bank rounded to menu horizons ($.221$, $1$ zero cell, leading in $9$ of $12$ cells) and approaching the menu hindsight ceiling of $.255$.

\subsection{Observation-Only Horizon Selectors}
\label{sec:selectors}
\label{sec:duality}

\input{tables/selector_comparison}

\noindent\textbf{Limits of Observation-Side Selection.}
When $d_t$ is unavailable, can an observation-only selector $g(o_t)$ surpass the best fixed horizon? Although a retrospective per-episode oracle exceeds the best fixed horizon substantially (Appendix~\ref{app:duality}), no deployable observation-only rule captures that headroom in Table~\ref{tab:selectors}. Training-free PACE and SG-AC match the best fixed horizon on Lift and Can, trail slightly on Push-T and Square, and degrade sharply on multi-stage Transport ($p < 10^{-4}$), while cross-horizon chunk dispersion (\emph{Disp}) ties the best fixed horizon within sampling noise across all five tasks. Replacing the $1$-NFE flow map with a $6$-NFE sampler lowers success across every selector due to added replanning latency. Supervised routers trained on privileged simulator states or policy latents with hindsight-best horizon labels also fail to beat the best fixed horizon on disjoint states (Appendix~\ref{app:duality}).

\begin{figure}[t]
\centering
\includegraphics[width=0.99\columnwidth]{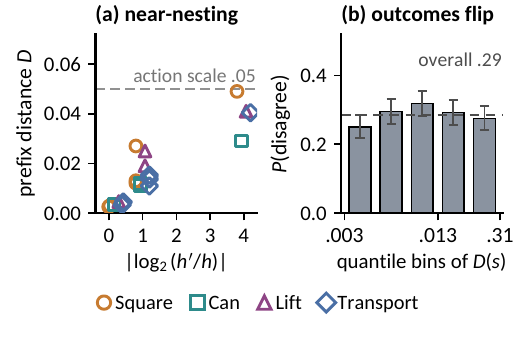}
\caption{\textbf{Action-space near-nesting and outcome disagreement.} (a)~Shared-prefix $\mathrm{L}1$ distance $D(h,h')$ vs.\ $|\log_2(h'/h)|$ stays below $.05$. (b)~Outcome disagreement across quantile bins of $D(s)$ on Square stays near $.29$.}
\label{fig:duality}
\end{figure}

\noindent\textbf{Action-Space Near-Nesting.}
Figure~\ref{fig:duality} reveals why comparison-based selectors lack discriminative signal in deterministic single-pass policies. Given a shared observation and source latent, candidate chunks for adjacent horizons differ by $.003$--$.005$ in normalized $[-1,1]$ action units and remain within $.05$ even between $h{=}2$ and $h{=}32$ across four tasks (Fig.~\ref{fig:duality}(a)). Yet binning states into five equal-count quantiles of per-state prefix distance $D(s)$ shows that outcome disagreement stays near $.29$ across all bins, including $.25$ in the tightest bin $D(s) \in [.003, .009]$ (Fig.~\ref{fig:duality}(b)). Because candidate prefixes nearly coincide while closed-loop outcomes diverge over repeated replans, effective horizon control relies on external deployment signals ($L, v$) instead of single-pass action dispersion across candidate prefixes.

\subsection{Ablation Studies}
\label{sec:ablation}

\input{tables/conditioning_ladder}

\noindent\textbf{Isolating Conditioning and Transport Scaling.}
Table~\ref{tab:ladder} disentangles random-prefix training, horizon conditioning, and $h/H_{\max}$ displacement scaling under identical training budgets. Removing $h$ from all modules while keeping random-prefix decoding supervision (\emph{No $h$ input}, encoding the full $32$-step target chunk) already lifts Square at $h{=}32$ from $.420$ to $.807$, showing that \textbf{\textit{prefix supervision stabilizes long horizons}} but leaves $h{=}2$ and $4$ weak ($.120, .330$). Injecting $h$ into the target encoder, flow network, and decoder without displacement scaling ($z_h = z + u_\theta$) raises $h{=}2, 4, 8$ to $.297, .497, .860$. Multiplying $u_\theta$ by $h/H_{\max}$ (\emph{Ours}) adds a further $+.103, +.116, +.057$ at $h{=}2, 4, 8$ (reaching $.400, .613, .917$) while matching at $h \ge 16$. Thus prefix supervision governs long horizons, whereas explicit $h$-conditioning and transport scaling drive short-horizon precision. The same monotonic ordering holds on Can ($.870 \to .917 \to .950$ at $h{=}2$), and on the action-space CP backbone (Push-T), adding $h$-conditioning improves $h{=}8, 16$ by $+.060, +.063$ and lifts off-menu $h{=}24$ from $.815$ to $.877$.

\noindent\textbf{Additional Design Choices.}
Further controlled ablations in Appendix~\ref{app:ablation} (Table~\ref{stab:ablation}) verify the remaining components: replacing the residual flow map with direct target prediction drops success uniformly across horizons; self-truncating our model's own $H_{\max}$ prediction degrades short horizons relative to native $h$ queries; continuous sinusoidal-MLP horizon embeddings and uniform menu sampling substantially outperform discrete lookup tables and inverse-$h$ weighting; and training on the sparse endpoint menu $\{2, 32\}$ fails on interior horizons, confirming that off-menu interpolation relies on spanning the target range.

%% file: tables/specialist_bank.tex
\begin{table}[t]
\centering
{\small\setlength{\tabcolsep}{1.1pt}\renewcommand{\arraystretch}{1.10}
\begin{tabular}{lccccc}
\toprule
\textbf{Method} & $\boldsymbol{h{=}2}$ & $\boldsymbol{h{=}4}$ & $\boldsymbol{h{=}8}$ & $\boldsymbol{h{=}16}$ & $\boldsymbol{h{=}32}$ \\
\midrule
Spec. & \underline{\textit{.017}}{\scriptsize${\pm}.012$} & \underline{\textit{.278}}{\scriptsize${\pm}.034$} & \underline{\textit{.846}}{\scriptsize${\pm}.035$} & \underline{\textit{.820}}{\scriptsize${\pm}.032$} & \underline{\textit{.423}}{\scriptsize${\pm}.042$} \\
Trunc. & $.000$ & $.000$ & $.260$ & $.350$ & $.420$ \\
\midrule
\rowcolor{black!5}
\textbf{Ours} & $\mathbf{.403}${\scriptsize${\pm}.038$} & $\mathbf{.619}${\scriptsize${\pm}.032$} & $\mathbf{.892}${\scriptsize${\pm}.024$} & $\mathbf{.837}${\scriptsize${\pm}.022$} & $\mathbf{.820}${\scriptsize${\pm}.029$} \\
\bottomrule
\end{tabular}}
\caption{\textbf{Comparison with per-horizon specialists on Square.} Success rate ($\uparrow$, $N{=}300$). Specialists ($5$ models) and Ours ($1$ model) report three-seed mean$\pm$std; Trunc.\ cuts the trained seed-$42$ $h{=}32$ specialist.}
\label{tab:noharm}
\end{table}

%% file: tables/best_horizon_coverage.tex
\begin{table}[t]
\centering
{\small\setlength{\tabcolsep}{3.6pt}\renewcommand{\arraystretch}{1.08}
\begin{tabular}{lccccc}
\toprule
\textbf{Method} & \textbf{Lift} & \textbf{Can} & \textbf{Square} & \textbf{Transp.} & \textbf{Push-T} \\
\midrule
DP ($h{=}8$) & $\mathbf{1.00}$ & $.760$ & $.413$ & $.537$ & \underline{\textit{.786}} \\
CP ($h{=}8$) & \underline{\textit{.967}} & \underline{\textit{.950}} & \underline{\textit{.643}} & $\mathbf{.753}$ & $.751$ \\
\midrule
\rowcolor{black!5}
\textbf{Ours (best $h$)} & $\mathbf{1.00}$ & $\mathbf{.963}$ & $\mathbf{.890}$ & \underline{\textit{.637}} & $\mathbf{.838}$ \\
\bottomrule
\end{tabular}}
\caption{\textbf{Best-horizon performance against standard baselines.} Success rate ($\uparrow$; Push-T: coverage, $N{=}300$). DP and CP run at standard $h{=}8$, while Ours reports the best menu horizon from one trained model.}
\label{tab:coverage}
\end{table}

%% file: tables/cross_backbone.tex
\begin{table}[t]
\centering
{\small\setlength{\tabcolsep}{3.6pt}\renewcommand{\arraystretch}{1.08}
\begin{tabular}{lccccc}
\toprule
\textbf{Task} & $\boldsymbol{h{=}8}$ & $\boldsymbol{h{=}16}$ & $\boldsymbol{h{=}32}$ & \textbf{Off-menu} & \textbf{Best fixed} \\
\midrule
\multicolumn{6}{l}{\emph{Consistency Policy backbone (\anyh{}-CP)}} \\
Push-T & $.847$ & \underline{\textit{.870}} & $.810$ & $\mathbf{.877}$ & $.750$ \\
Square & $.623$ & $.657$ & $.630$ & \underline{\textit{.670}} & $\mathbf{.677}$ \\
Lift   & $.950$ & \underline{\textit{.963}} & $.943$ & \underline{\textit{.963}} & $\mathbf{.967}$ \\
\midrule
\multicolumn{6}{l}{\emph{Vision-language-action backbone (\anyh{}-$\pi_{0.5}$), RoboTwin~$2.0$}} \\
Grab Roller & $.913$ & $.937$ & \underline{\textit{.963}} & $\mathbf{.987}$ & \underline{\textit{.963}} \\
Dump Bin    & $.637$ & \underline{\textit{.783}} & $\mathbf{.850}$ & $.777$ & $\mathbf{.850}$ \\
Stack Bowls & \underline{\textit{.877}} & $\mathbf{.883}$ & $.873$ & $.870$ & $.847$ \\
\bottomrule
\end{tabular}}
\caption{\textbf{Transfer to Consistency Policy and $\pi_{0.5}$ backbones.} Success rate ($\uparrow$; Push-T: coverage, $N{=}300$). \emph{Off-menu} is the strongest untrained integer, and \emph{Best fixed} is the strongest fixed baseline across menu horizons.}
\label{tab:crossbackbone}
\end{table}

%% file: tables/hardware_latency.tex
\begin{table}[t]
\centering
{\small\setlength{\tabcolsep}{3.8pt}\renewcommand{\arraystretch}{1.08}
\begin{tabular}{lcccc}
\toprule
\textbf{Policy} & \shortstack{$\boldsymbol{\tau{=}0.2}$\,\textbf{s}\\($h_{\min}{=}8$)} & \shortstack{$\boldsymbol{\tau{=}0.5}$\,\textbf{s}\\($h_{\min}{=}17$)} & \shortstack{$\boldsymbol{\tau{=}1.0}$\,\textbf{s}\\($h_{\min}{=}32$)} & \textbf{Total} \\
\midrule
Fixed $h{=}8$  & $\mathbf{20/20}$ & $4/20$ & $0/20$ & $24/60$ \\
Fixed $h{=}16$ & \underline{\textit{19/20}} & \underline{\textit{19/20}} & $2/20$ & $40/60$ \\
Fixed $h{=}32$ & $16/20$ & $17/20$ & \underline{\textit{18/20}} & \underline{\textit{51/60}} \\
\midrule
\rowcolor{black!5}
\textbf{Ours (dial)} & $\mathbf{20/20}$ & $\mathbf{20/20}$ & $\mathbf{19/20}$ & $\mathbf{59/60}$ \\
\bottomrule
\end{tabular}}
\caption{\textbf{Physical-robot evaluation under injected latency.} Static pick-and-place ($15$\,Hz), successes out of $20$ ($\uparrow$). Fixed $h{=}8, 16$ fail once $2L>h$ and $h{=}32$ overshoots at $\tau{=}0.2$\,s, whereas our online dial completes $59$ of $60$ trials.}
\label{tab:realrobot}
\end{table}

%% file: tables/conveyor_deployment.tex
\begin{table}[t]
\centering
{\small\setlength{\tabcolsep}{2.4pt}\renewcommand{\arraystretch}{1.08}
\begin{tabular}{lcccc}
\toprule
\textbf{Deployment Policy} & \textbf{Mdl} & \textbf{Off} & \textbf{Mean SR $\uparrow$} & \textbf{Zero $\downarrow$} \\
\midrule
Best fixed specialist ($h{=}16$) & $1$ & \xmark & $.190$ & $1$ \\
Ours, fixed $h{=}2$  & $1$ & \xmark & $.063$ & $8$ \\
Ours, fixed $h{=}8$  & $1$ & \xmark & $.130$ & $4$ \\
Ours, fixed $h{=}16$ & $1$ & \xmark & $.204$ & $1$ \\
Ours, fixed $h{=}32$ & $1$ & \xmark & $.183$ & $2$ \\
\midrule
Bank + $g(L)$ (nearest) & $4$ & \xmark & $.178$ & $1$ \\
Bank + LOOCV $g_{-c}$ (rounded) & $4$ & \xmark & \underline{\textit{.221}} & $1$ \\
Ours + $g(L)$ (round up) & $1$ & \xmark & $.205$ & $1$ \\
Ours + $g(L)$ (nearest)  & $1$ & \xmark & $.186$ & $\mathbf{0}$ \\
Ours + $g(L)$ (native)   & $1$ & \cmark & $.175$ & $2$ \\
\rowcolor{black!5}
\textbf{Ours + LOOCV $g_{-c}$ (native)} & $\mathbf{1}$ & \cmark & $\mathbf{.240}$ & $\mathbf{0}$ \\
\midrule
Hindsight cell-best (menu) & $1$ & \xmark & $.255$ & $0$ \\
\bottomrule
\end{tabular}}
\caption{\textbf{Conveyor deployment across belt speeds and latencies.} Mean success ($\uparrow$) and zero-success cells ($\downarrow$) over $12$ cells ($N{=}300$). Under identical LOOCV $g_{-c}$, native off-menu queries beat the specialist bank.}
\label{tab:conveyor}
\end{table}

%% file: tables/selector_comparison.tex
\begin{table}[t]
\centering
{\small\setlength{\tabcolsep}{2.9pt}\renewcommand{\arraystretch}{1.08}
\begin{tabular}{lcccccccc}
\toprule
& \multicolumn{4}{c}{$\mathbf{1}$-\textbf{NFE}} & \multicolumn{4}{c}{$\mathbf{6}$-\textbf{NFE}} \\
\cmidrule(lr){2-5}\cmidrule(lr){6-9}
\textbf{Task} & \textbf{Best} & \textbf{PACE} & \textbf{SG} & \textbf{Disp} & \textbf{Best} & \textbf{PACE} & \textbf{SG} & \textbf{Disp} \\
\midrule
Transport & $\mathbf{.633}$ & $.443$ & $.443$ & $\mathbf{.633}$ & $\mathbf{.600}$ & $.333$ & $.317$ & \underline{\textit{.517}} \\
Can       & \underline{\textit{.943}} & \underline{\textit{.943}} & $.907$ & $\mathbf{.953}$ & $\mathbf{.923}$ & \underline{\textit{.887}} & $.833$ & \underline{\textit{.887}} \\
Lift      & $\mathbf{1.00}$ & $\mathbf{1.00}$ & $.980$ & $\mathbf{1.00}$ & $\mathbf{.987}$ & \underline{\textit{.970}} & $.937$ & $.963$ \\
Push-T    & \underline{\textit{.798}} & $.775$ & $.777$ & $\mathbf{.802}$ & $\mathbf{.770}$ & $.657$ & $.603$ & \underline{\textit{.687}} \\
Square    & \underline{\textit{.787}} & $.713$ & $.747$ & $\mathbf{.833}$ & $\mathbf{.753}$ & $.623$ & $.650$ & \underline{\textit{.703}} \\
\bottomrule
\end{tabular}}
\caption{\textbf{Comparison of observation-only horizon selectors.} Success rate ($\uparrow$; Push-T: coverage, $N{=}300$). No selector significantly beats the best fixed horizon (\emph{Best}); PACE and SG-AC (\emph{SG}) drop on Transport ($p<10^{-4}$).}
\label{tab:selectors}
\end{table}

%% file: tables/conditioning_ladder.tex
\begin{table}[t]
\centering
{\small\setlength{\tabcolsep}{1.3pt}\renewcommand{\arraystretch}{1.08}
\begin{tabular}{lcccccc}
\toprule
\textbf{Variant} & $\boldsymbol{h{=}2}$ & $\boldsymbol{h{=}4}$ & $\boldsymbol{h{=}8}$ & $\boldsymbol{h{=}16}$ & $\boldsymbol{h{=}24^\star}$ & $\boldsymbol{h{=}32}$ \\
\midrule
\multicolumn{7}{l}{\emph{A2A backbone, Square ($N{=}300$, seed $42$)}} \\
Trunc.\ ($h{=}32$) & $.000$ & $.000$ & $.260$ & $.350$ & -- & $.420$ \\
No $h$ input & $.120$ & $.330$ & $.753$ & $.810$ & -- & $.807$ \\
$+$ $h$ cond. & \underline{\textit{.297}} & \underline{\textit{.497}} & \underline{\textit{.860}} & \underline{\textit{.823}} & -- & $\mathbf{.823}$ \\
\rowcolor{black!5}
\textbf{$+$ scaling (Ours)} & $\mathbf{.400}$ & $\mathbf{.613}$ & $\mathbf{.917}$ & $\mathbf{.833}$ & $\mathbf{.820}$ & \underline{\textit{.817}} \\
\midrule
\multicolumn{7}{l}{\emph{A2A backbone, Can ($N{=}300$, seed $42$)}} \\
No $h$ input & $.870$ & $.927$ & $.950$ & $.960$ & -- & $.940$ \\
$+$ $h$ cond. & \underline{\textit{.917}} & \underline{\textit{.947}} & \underline{\textit{.957}} & $\mathbf{.963}$ & -- & $\mathbf{.943}$ \\
\rowcolor{black!5}
\textbf{$+$ scaling (Ours)} & $\mathbf{.950}$ & $\mathbf{.963}$ & $\mathbf{.963}$ & $\mathbf{.963}$ & $\mathbf{.923}$ & $\mathbf{.943}$ \\
\midrule
\multicolumn{7}{l}{\emph{CP backbone, Push-T ($N{=}300$; distilled without scaling)}} \\
No $h$ input & -- & -- & $.787$ & $.807$ & $.815$ & $\mathbf{.810}$ \\
\rowcolor{black!5}
\textbf{$+$ $h$ cond.\ (Ours)} & -- & -- & $\mathbf{.847}$ & $\mathbf{.870}$ & $\mathbf{.877}$ & $\mathbf{.810}$ \\
\bottomrule
\end{tabular}}
\caption{\textbf{Ablation on horizon conditioning and transport scaling.} Success rate ($\uparrow$; Push-T: coverage; $^\star$off-menu $h{=}24$). Prefix supervision carries long horizons, while $h$-conditioning and scaling drive short and off-menu horizons.}
\label{tab:ladder}
\end{table}

%% file: sections/discussion_and_limitations.tex
\section{Discussion and Limitations}
\label{sec:limitations}

\noindent\textbf{Scope of Horizon Addressability and Calibration.}
\anyh{} makes integer horizons within the trained bounds $[2, H_{\max}]$ natively executable by one model; it does not extrapolate beyond $H_{\max}$ or interpolate reliably when intermediate menu anchors are omitted (Table~\ref{stab:ablation}). Similarly, addressability solves horizon execution while leaving horizon selection to an external controller. Latency adaptation via $g(L) = \mathrm{clip}_{[2, H_{\max}]}(\lceil 2L + m \rceil)$ requires only measured system delay and zero task labels, whereas adapting to scene dynamics via $g(L,v)$ requires a measurable speed signal and one-time offline calibration rollouts, which carries the same evaluation cost needed to choose among a bank of fixed specialists while eliminating per-horizon policy training ($5$ models reduced to $1$). Under a known, constant operating condition where both bounds overlap, a well-chosen fixed specialist remains competitive at its trained horizon.

\noindent\textbf{Physical Dynamics and Benchmark Scope.}
Our physical Franka experiments validate real-time latency adaptation and open-loop overshoot in static scenes across constant per-condition delays, whereas dynamic object motion and simultaneous latency-speed variation are evaluated on the simulated conveyor; testing closed-loop horizon control with tracked moving objects and within-episode delay spikes on physical hardware is an important direction for future work. In addition, due to VLA fine-tuning cost, our $\pi_{0.5}$ instantiation covers three representative RoboTwin~2.0 tasks, and bimanual Transport uses $84\times 84$ visual inputs where standard baselines use $128\times 128$. Scaling horizon-conditioned action heads to multi-task VLA pretraining and learning label-free predictors of $h_{\max}(v)$ from visual motion cues remain natural directions for future work.

%% file: sections/conclusion.tex
\section{Conclusion}
\label{sec:conclusion}

We presented \anyh{}, an action-chunking framework that turns the execution horizon into an explicit runtime command over $[2, H_{\max}]$. Combining horizon-conditioned prefix supervision with a horizon-scaled single-pass flow map enables one set of weights to match or surpass per-horizon specialists across three policy backbones, interpolate smoothly to untrained integer horizons, and run $11$--$12\times$ faster than ten-step flow integration. Decoupling horizon execution from external horizon selection clarifies why observation-only selectors plateau under action-space near-nesting while enabling condition-aware controllers to outperform multi-model specialist banks on a moving conveyor and complete $59$ of $60$ physical-robot trials across variable inference delays.

%% file: appendix.tex
\section{Implementation Details}
\label{app:impl}

Our primary instantiation builds on the A2A~\cite{a2a2026} architecture and training configuration, modifying the flow-map objective and adding horizon conditioning across the autoencoder and flow network with no per-task tuning.

\noindent\textbf{Architecture and Horizon Conditioning.}
In the final recipe, each camera view is encoded by its own ImageNet-initialized ResNet-18 with GroupNorm, random $76\times76$ crops of the $84\times84$ input during training (center crops at evaluation), and ImageNet-statistics normalization; the image features and the proprioceptive state of the last $8$ observations are projected to the $512$-dimensional condition. The history encoder $E_{\mathrm{hist}}$ applies three strided 1-D convolutions to the same $8$-step proprioceptive history and produces the source latent $z \in \mathbb{R}^{512}$. The target encoder $E_{\mathrm{fut}}$ is an MLP over the flattened zero-padded chunk concatenated with the horizon embedding, and the decoder $D_\theta$ adds the horizon embedding to its input projection before $4$ MLP blocks (both of width $512$); the flow network $u_\theta$ uses a $4$-layer residual modulation stack (hidden dimension $512$, MLP ratio $4$). The normalized command $\bar{h} = h / H_{\max}$ is mapped by sinusoidal features and a two-layer MLP in $E_{\mathrm{fut}}$, $u_\theta$, and $D_\theta$, modulating all three modules alongside the flow-time pathway in $u_\theta$.

\noindent\textbf{Training Objective and Optimization.}
During training, each demonstration chunk samples $h \sim \mathcal{U}(\{2,4,8,16,32\})$ ($H_{\max}=32$). The target encoder encodes the zero-padded $h$-step action prefix $a^{\mathrm{pad}}_{1:h}$ conditioned on $h$ to produce $e_h = E_{\mathrm{fut}}(a^{\mathrm{pad}}_{1:h}, h)$. Optimization minimizes Eq.~\ref{eq:objective} with $\lambda_{z} = 2$ and $\lambda_{\mathrm{rec}} = 0.5$, reconstructing both $\hat{a}^{(h)} = D_\theta(z_h, h)$ and $\tilde{a}^{(h)} = D_\theta(e_h, h)$ over positions $1 \le i \le h$; no Jacobian-vector-product MeanFlow term or KL penalty is applied. All models use AdamW (learning rate $10^{-4}$, $\beta=(0.95, 0.999)$, weight decay $10^{-6}$), a $500$-step linear warmup into a cosine schedule, exponential moving average weights (power $0.75$), batch size $32$, $250$ steps per epoch for $300$ epochs, and $84\times 84$ images.

\noindent\textbf{Compute and Timing Hardware.}
Simulated models were trained and evaluated on single NVIDIA H200 GPUs using PyTorch~2.7.0 and CUDA~12.8 on Python~3.10. Physical-robot inference ran on an NVIDIA RTX~5090 driving the $15$\,Hz Franka control loop. On the benchmark H200 GPU, repeated menu queries $h \in \{2, 8, 16, 32\}$ take $5.77$--$6.13$\,ms per chunk ($8.82$\,ms on a single unrepeated $h{=}4$ pass), compared with ${\approx}68$\,ms over $10$ evaluations for the iterative flow baseline ($11$--$12\times$ speedup). Across $1{,}147$ logged hardware replans on the RTX~5090, the $1$-NFE forward pass takes $4.3$\,ms median (varying by under $0.5$\,ms across $h \in \{2,4,8,16\}$), and full end-to-end replanning including camera preprocessing takes ${\approx}9.5$\,ms.

\section{Protocol and Per-Seed Details}
\label{app:protocol}

\input{tables/seed_breakdown}

\noindent\textbf{Checkpoint Generations and Per-Seed Breakdown.}
Table~\ref{stab:seeds} reports the full three-seed Square comparison summarized in Table~\ref{tab:noharm}: \anyh{} exceeds the seed-matched specialist in every one of the $15$ seed-horizon cells, with per-cell standard deviation at most $.042$. Across the development cycle, auxiliary diagnostics in Appendices~\ref{app:duality}--\ref{app:ablation} reference earlier training generations on Square: \emph{Base} (multi-human demonstrations, minimal augmentation; used in Table~\ref{stab:ablation} blocks 3--6 and Fig.~\ref{fig:duality}(b)), \emph{Full} (multi-human demonstrations with full augmentation; Table~\ref{stab:ablation} blocks 1--2, $N{=}280$), \emph{Strong} (proficient-human demonstrations with fine-tuning; Table~\ref{tab:selectors} and strong-tier union diagnostics), and \emph{Retrained} (final proficient-human recipe; Tables~\ref{tab:noharm}, \ref{tab:ladder}, \ref{stab:seeds}, and Fig.~\ref{fig:offmenu}(a)). Table~\ref{tab:coverage} uses multi-human demonstrations on Lift, Can, and Square and proficient-human demonstrations on Transport ($84\times 84$ versus $128\times 128$ baselines; ToolHang is similarly resolution-bottlenecked at $84\times 84$). Under the standard unconstrained robomimic evaluation distribution, our Diffusion Policy reproduction reaches ${\approx}.92$ on Square, confirming baseline fidelity; extending DP training from $300$ to $1{,}000$ epochs shifts Lift, Can, and Square by at most $+.017$ ($+.066$ on Transport).

\noindent\textbf{Conveyor Protocol and Specialist Bank.}
The conveyor grid crosses belt speeds $v \in \{0.05, 0.07, 0.09, 0.11\}$\,m/s with one-way latencies $L \in \{0, 4, 8\}$ control steps ($12$ cells, $N{=}300$ rollouts per cell). All policies run under RTC-style asynchronous execution~\cite{rtc2025}. Evaluating four separately trained conveyor specialists ($h \in \{2, 8, 16, 32\}$) across all $12$ cells yields mean success rates of $.040, .118, .190, .168$ with $10, 5, 1, 3$ zero-success cells, respectively (best fixed specialist $.190$ at $h{=}16$, closely matching our single model's fixed-$h{=}16$ query of $.204$ in Table~\ref{tab:conveyor}). For the two-signal controller $g_{-c}(L,v) = \mathrm{clip}_{[2,32]}(\mathrm{round}(\alpha L + \beta v + \gamma))$, each cell $c$ fits $(\alpha,\beta,\gamma)$ by ordinary least squares to the empirically optimal menu horizons of the other $11$ cells ($300 \times 11$ calibration episodes per horizon, a one-time offline cost identical for any specialist bank). Under the full-grid fit $2L - 70v + 5.5$, integer commands are $2$ across all four speeds at $L{=}0$, $10, 9, 7, 6$ at $L{=}4$, and $18, 17, 15, 14$ at $L{=}8$ ($8$ of $12$ off-menu). Rounding those exact LOOCV commands onto $\{2,8,16,32\}$ for the four-model specialist bank scores $.221$ with $1$ zero-success cell (where rounding $h{\approx}6$ to $8$ fails on a fast belt), whereas native execution on one \anyh{} model reaches $.240$ with $0$ zero-success cells and leads in $9$ of $12$ cells.

\noindent\textbf{Constant-Signal Boundary and CP-Can Checkpoints.}
When latency is known and constant, a fixed specialist chosen for that delay can match an online rule: on CP-Push-T, fixed $h{=}8$ leads at $L{=}0$ ($.805$ vs.\ $.747$ for $g(L)$) and trails both fixed $h{=}16$ and $g(L)$ at $L{=}8$ ($.554$ vs.\ $.617/.625$). On CP-Can, consistency distillation exhibits severe epoch-to-epoch success oscillation ($.033$ to $.644$) despite flat validation loss ($.033$--$.037$); evaluated at matched training epochs ($100, 200, 490$), \anyh{}-CP exceeds fixed CP in every pair ($.644$ vs.\ $.168$, $.099$ vs.\ $.033$, and $.300$ vs.\ $.177$).

\section{Physical-Robot Evaluations and Rollouts}
\label{app:realrobot}

\begin{figure*}[p]
\centering
\includegraphics[height=0.82\textheight,keepaspectratio]{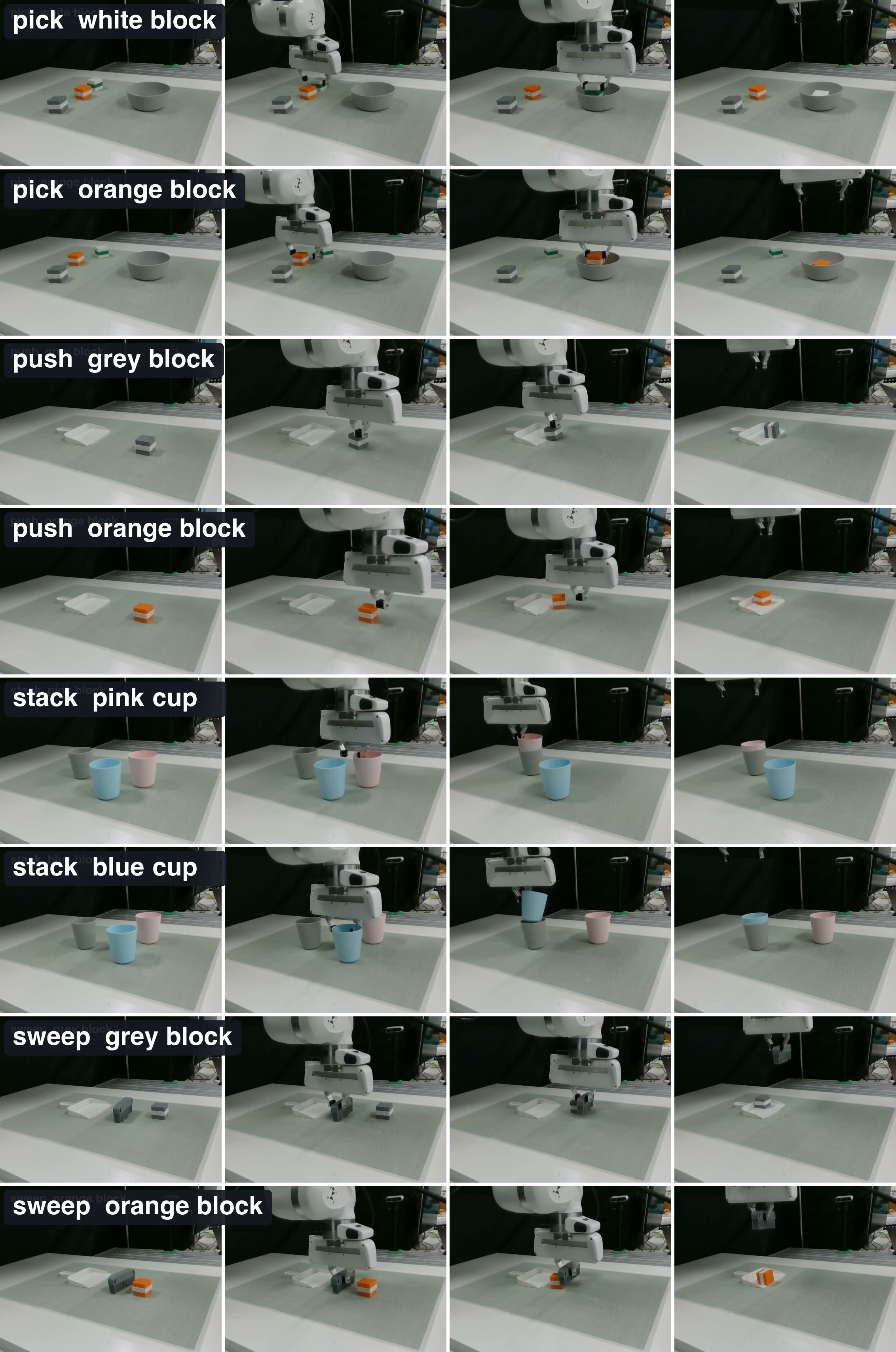}
\caption{\textbf{Qualitative physical-robot rollouts across eight Franka tasks.} Four skill families with two objects each, executed at $1$-NFE per replan; each row shows four frames from initial state to completion.}
\label{fig:realrobot_montage}
\end{figure*}

Figure~\ref{fig:realrobot_montage} illustrates single-pass \anyh{} policies completing all eight physical Franka tasks across four manipulation families (picking into a bowl, pushing to a goal, cup stacking, and sweeping, two objects per family; one policy per task following A2A). In zero-added-latency checks against separately trained fixed specialists ($20$ trials per cell across two tasks), \anyh{} matches or exceeds fixed controls at both $h{=}8$ and $h{=}16$ ($20/20$ vs.\ $19/20$ on pick-and-place at $h{=}16$) and matches them at untrained $h{=}12$.

\section{Selector and Near-Nesting Diagnostics}
\label{app:duality}

\noindent\textbf{Retrospective Headroom and Set Overlap.}
An oracle that selects a successful menu horizon whenever one exists exceeds the best fixed horizon by $+.280$ on base-generation Square ($.317 \to .597$, solving $179$ vs.\ $95$ of $300$ episodes; pairwise Jaccard overlaps $J(4,8){=}.35$, $J(2,16){=}.15$, $J(4,32){=}.18$), by $+.170$ on strong-generation Square ($.783 \to .953$, $J{=}.76, .44, .31$), and by $+.370$ on ToolHang. Per-state headroom persists across model strengths.

\noindent\textbf{Selector Thresholds and Supervised Routers.}
All training-free selectors in Table~\ref{tab:selectors} use fixed default thresholds without per-task tuning: cross-horizon dispersion threshold $.05$, SG-AC cosine threshold $.97$, and PACE minimum prefix $2$. We additionally trained two outcome-supervised controllers using hindsight-best horizon labels: a full-state classifier cross-fitted over $N{=}2{,}000$ Square episodes recovered $0$ of the $315$ disjoint test episodes where an alternative horizon succeeded while the best fixed horizon failed, and a latent-space classification head tied the best fixed horizon within one standard error. An ensemble-dispersion router likewise trailed the best fixed $h{=}8$ policy on disjoint test states ($.294$ vs.\ $.340$). Because each candidate chunk is a deterministic function of $(o, z, h)$ and shares prefixes within $D(h,h') \le .05$ (Fig.~\ref{fig:duality}(a)), single-pass trajectories carry minimal information about closed-loop outcome divergence (Fig.~\ref{fig:duality}(b)).

\section{Extended Ablations}
\label{app:ablation}

\input{tables/controlled_ablations}

Table~\ref{stab:ablation} reports six supplementary ablation blocks on Square. Flow-map residual transport outperforms direct target prediction by $.046$--$.100$ across all five menu horizons (block~1), and native $h$-queries outperform self-truncating the model's $H_{\max}$ output by $.066$--$.135$ for $h < H_{\max}$ while coinciding identically at $h{=}32$ (block~2). Continuous sinusoidal-MLP horizon embeddings more than double mean menu success over discrete lookup embeddings ($.191$ vs.\ $.077$, block~3), and uniform menu sampling outperforms inverse-$h$ weighting ($.191$ vs.\ $.091$, block~4). Narrowing $H_{\max}$ to $16$ collapses performance on this task, while training only on endpoints $\{2, 32\}$ yields $.000$ across $h \in \{2,4,8,16\}$ and $.257$ at $h{=}32$, confirming that interior interpolation requires intermediate menu anchors (block~5). Finally, an $h{=}8$ specialist trained for the exact total gradient steps of \anyh{} scores $.150$ at $h{=}8$ versus $.290$ for our base model and $.000$--$.012$ elsewhere (block~6). Executing only the first action per replan ($h_{\mathrm{exec}}{=}1$) on the strong checkpoint flattens success across prediction lengths ($.69$--$.71$ vs.\ $.767$ committed at $h{=}8$; specialist $h{=}2,4$ in block~6 evaluated on $N{=}240, 170$) while multiplying inference cost, and adding a semigroup composition penalty lowered success across all horizons.

%% file: tables/seed_breakdown.tex
\begin{table}[t]
\centering
{\footnotesize\setlength{\tabcolsep}{0.7pt}\renewcommand{\arraystretch}{1.08}
\begin{tabular}{lccccc}
\toprule
\textbf{Run} & $\boldsymbol{h{=}2}$ & $\boldsymbol{h{=}4}$ & $\boldsymbol{h{=}8}$ & $\boldsymbol{h{=}16}$ & $\boldsymbol{h{=}32}$ \\
\midrule
Spec.-$42$ & $.007$ & $.280$ & $.847$ & $.817$ & $.420$ \\
Spec.-$43$ & $.030$ & $.243$ & $.880$ & $.853$ & $.383$ \\
Spec.-$44$ & $.013$ & $.310$ & $.810$ & $.790$ & $.467$ \\
Mean & $.017${\scriptsize${\pm}.012$} & $.278${\scriptsize${\pm}.034$} & $.846${\scriptsize${\pm}.035$} & $.820${\scriptsize${\pm}.032$} & $.423${\scriptsize${\pm}.042$} \\
\midrule
\rowcolor{black!5}
\textbf{Ours-$42$} & $\mathbf{.400}$ & $\mathbf{.613}$ & $\mathbf{.917}$ & $\mathbf{.833}$ & $\mathbf{.817}$ \\
\rowcolor{black!5}
\textbf{Ours-$43$} & $\mathbf{.367}$ & $\mathbf{.590}$ & $\mathbf{.890}$ & $\mathbf{.860}$ & $\mathbf{.793}$ \\
\rowcolor{black!5}
\textbf{Ours-$44$} & $\mathbf{.443}$ & $\mathbf{.653}$ & $\mathbf{.870}$ & $\mathbf{.817}$ & $\mathbf{.850}$ \\
\rowcolor{black!5}
\textbf{Mean} & $\mathbf{.403}${\scriptsize${\pm}.038$} & $\mathbf{.619}${\scriptsize${\pm}.032$} & $\mathbf{.892}${\scriptsize${\pm}.024$} & $\mathbf{.837}${\scriptsize${\pm}.022$} & $\mathbf{.820}${\scriptsize${\pm}.029$} \\
\bottomrule
\end{tabular}}
\caption{\textbf{Per-seed comparison on Square.} Success rate ($\uparrow$, $N{=}300$, shared initial states); Ours beats the matched specialist in all $15$ cells.}
\label{stab:seeds}
\end{table}

%% file: tables/controlled_ablations.tex
\begin{table}[t]
\centering
{\small\setlength{\tabcolsep}{1.8pt}\renewcommand{\arraystretch}{1.08}
\begin{tabular}{lccccc}
\toprule
\textbf{Variant} & $\boldsymbol{h{=}2}$ & $\boldsymbol{h{=}4}$ & $\boldsymbol{h{=}8}$ & $\boldsymbol{h{=}16}$ & $\boldsymbol{h{=}32}$ \\
\midrule
\multicolumn{6}{l}{\emph{Output parameterization (full generation, $N{=}280$)}} \\
Direct regression & $.714$ & $.750$ & $.757$ & $.686$ & $.289$ \\
\rowcolor{black!5}
\textbf{Flow map (Ours)} & $\mathbf{.760}$ & $\mathbf{.850}$ & $\mathbf{.830}$ & $\mathbf{.733}$ & $\mathbf{.370}$ \\
\midrule
\multicolumn{6}{l}{\emph{Inference-side conditioning (full generation, $N{=}280$)}} \\
Self-truncated $H_{\max}$ & $.625$ & $.732$ & $.725$ & $.667$ & $\mathbf{.370}$ \\
\rowcolor{black!5}
\textbf{Native $h$ query (Ours)} & $\mathbf{.760}$ & $\mathbf{.850}$ & $\mathbf{.830}$ & $\mathbf{.733}$ & $\mathbf{.370}$ \\
\midrule
\multicolumn{6}{l}{\emph{Horizon representation (base generation, $N{=}300$)}} \\
Discrete emb. & $.000$ & $.090$ & $.090$ & $.120$ & $.087$ \\
\rowcolor{black!5}
\textbf{Continuous emb.\ (Ours)} & $\mathbf{.033}$ & $\mathbf{.247}$ & $\mathbf{.290}$ & $\mathbf{.237}$ & $\mathbf{.147}$ \\
\midrule
\multicolumn{6}{l}{\emph{Horizon sampling (base generation, $N{=}300$)}} \\
Inverse-$h$ sampling & $\mathbf{.057}$ & $.070$ & $.120$ & $.143$ & $.067$ \\
\rowcolor{black!5}
\textbf{Uniform sampling (Ours)} & $.033$ & $\mathbf{.247}$ & $\mathbf{.290}$ & $\mathbf{.237}$ & $\mathbf{.147}$ \\
\midrule
\multicolumn{6}{l}{\emph{Training-horizon coverage (base generation, $N{=}300$)}} \\
$H_{\max}{=}16$ & $.017$ & $.023$ & $.007$ & $.030$ & $.017$ \\
$H_{\max}{=}64$ & $\mathbf{.047}$ & \underline{\textit{.147}} & \underline{\textit{.213}} & $\mathbf{.283}$ & \underline{\textit{.197}} \\
Sparse $\{2,32\}$ & $.000$ & $.000$ & $.000$ & $.000$ & $\mathbf{.257}$ \\
\rowcolor{black!5}
\textbf{Menu $\{2..32\}$ (Ours)} & \underline{\textit{.033}} & $\mathbf{.247}$ & $\mathbf{.290}$ & \underline{\textit{.237}} & $.147$ \\
\midrule
\multicolumn{6}{l}{\emph{Equal-compute fixed control (base generation, $N{=}300$)}} \\
$h{=}8$ specialist & $.000$ & $.012$ & $.150$ & $.000$ & $.000$ \\
\rowcolor{black!5}
\textbf{Ours (base)} & $\mathbf{.033}$ & $\mathbf{.247}$ & $\mathbf{.290}$ & $\mathbf{.237}$ & $\mathbf{.147}$ \\
\bottomrule
\end{tabular}}
\caption{\textbf{Additional design ablations on Square.} Success rate ($\uparrow$), comparable within blocks: blocks 1--2 use full generation ($N{=}280$); blocks 3--6 use base ($N{=}300$).}
\label{stab:ablation}
\end{table}

%% file: main.bbl
\begin{thebibliography}{44}
\providecommand{\natexlab}[1]{#1}

\bibitem[{Bjorck et~al.(2025)Bjorck, Castaneda, Cherniadev et~al.}]{gr00t2025}
Bjorck, J.; Castaneda, F.; Cherniadev, N.; et~al. 2025.
\newblock {GR00T} {N1}: An Open Foundation Model for Generalist Humanoid
  Robots.
\newblock \emph{arXiv preprint arXiv:2503.14734}.

\bibitem[{Black et~al.(2025)Black, Brown, Darpinian et~al.}]{pi052025}
Black, K.; Brown, N.; Darpinian, J.; et~al. 2025.
\newblock $\pi_{0.5}$: A Vision-Language-Action Model with Open-World
  Generalization.
\newblock \emph{arXiv preprint arXiv:2504.16054}.

\bibitem[{Black et~al.(2024)Black, Brown, Driess et~al.}]{pi02024}
Black, K.; Brown, N.; Driess, D.; et~al. 2024.
\newblock $\pi_0$: A Vision-Language-Action Flow Model for General Robot
  Control.
\newblock \emph{arXiv preprint arXiv:2410.24164}.
\newblock RSS 2025.

\bibitem[{Black, Galliker, and Levine(2025)}]{rtc2025}
Black, K.; Galliker, M.~Y.; and Levine, S. 2025.
\newblock Real-Time Execution of Action Chunking Flow Policies.
\newblock \emph{arXiv preprint arXiv:2506.07339}.

\bibitem[{Brohan et~al.(2023)Brohan, Brown, Carbajal et~al.}]{rt22023}
Brohan, A.; Brown, N.; Carbajal, J.; et~al. 2023.
\newblock {RT-2}: Vision-Language-Action Models Transfer Web Knowledge to
  Robotic Control.
\newblock \emph{arXiv preprint arXiv:2307.15818}.
\newblock CoRL 2023.

\bibitem[{Cai et~al.(2026)Cai, Ling, Chu, Liu, Kang, Liang, Xu, Mao, Zhang,
  Yang, Ying, Zheng, and Mu}]{ahawam2026}
Cai, J.; Ling, L.; Chu, S.; Liu, Z.; Kang, J.; Liang, Z.; Xu, W.; Mao, Y.;
  Zhang, W.; Yang, X.; Ying, R.; Zheng, R.; and Mu, Y. 2026.
\newblock {AHA-WAM}: Asynchronous Horizon-Adaptive World-Action Modeling with
  Observation-Guided Context Routing.
\newblock \emph{arXiv preprint arXiv:2606.09811}.

\bibitem[{Chen et~al.(2026)Chen, Wang, Chen, Li, He, Zhang, and Wu}]{a32026}
Chen, F.; Wang, X.; Chen, Y.; Li, B.; He, Y.; Zhang, Z.; and Wu, Y. 2026.
\newblock Dynamic Execution Commitment of Vision-Language-Action Models.
\newblock \emph{arXiv preprint arXiv:2605.11567}.

\bibitem[{Chen et~al.(2025)Chen, Chen, Chen et~al.}]{robotwin2025}
Chen, T.; Chen, Z.; Chen, B.; et~al. 2025.
\newblock RoboTwin 2.0: A Scalable Data Generator and Benchmark with Strong
  Domain Randomization for Robust Bimanual Robotic Manipulation.
\newblock \emph{arXiv preprint arXiv:2506.18088}.

\bibitem[{Chi et~al.(2023)Chi, Feng, Du, Xu, Cousineau, Burchfiel, and
  Song}]{dp2023}
Chi, C.; Feng, S.; Du, Y.; Xu, Z.; Cousineau, E.; Burchfiel, B.; and Song, S.
  2023.
\newblock Diffusion Policy: Visuomotor Policy Learning via Action Diffusion.
\newblock \emph{arXiv preprint arXiv:2303.04137}.
\newblock RSS 2023.

\bibitem[{Feng et~al.(2026)Feng, Cheng, Shi, Han, Yan, Hong, Tian, and
  Jiang}]{dvac2026}
Feng, X.; Cheng, Y.; Shi, C.; Han, B.; Yan, Y.; Hong, Y.; Tian, Z.; and Jiang,
  L. 2026.
\newblock Denoising Tells When to Replan: Denoising-Variance Adaptive Chunking
  for Flow-Based Robot Policies.
\newblock \emph{arXiv preprint arXiv:2606.03847}.

\bibitem[{{Figure AI}(2026)}]{figure2026helixlogistics}
{Figure AI}. 2026.
\newblock Helix: Accelerating Real-World Logistics.
\newblock \url{https://www.figure.ai/news/helix-logistics}.
\newblock Livestreamed conveyor package-sorting demonstration, May 2026.

\bibitem[{Florence et~al.(2021)Florence, Lynch, Zeng et~al.}]{florence2022ibc}
Florence, P.; Lynch, C.; Zeng, A.; et~al. 2021.
\newblock Implicit Behavioral Cloning.
\newblock \emph{arXiv preprint arXiv:2109.00137}.
\newblock CoRL 2021.

\bibitem[{Frans et~al.(2025)Frans, Hafner, Levine, and
  Abbeel}]{frans2025shortcut}
Frans, K.; Hafner, D.; Levine, S.; and Abbeel, P. 2025.
\newblock One Step Diffusion via Shortcut Models.
\newblock \emph{arXiv preprint arXiv:2410.12557}.
\newblock ICLR 2025.

\bibitem[{Geng et~al.(2025)Geng, Deng, Bai, Kolter, and He}]{meanflow2025}
Geng, Z.; Deng, M.; Bai, X.; Kolter, J.~Z.; and He, K. 2025.
\newblock Mean Flows for One-step Generative Modeling.
\newblock \emph{arXiv preprint arXiv:2505.13447}.

\bibitem[{Gu et~al.(2026)Gu, Fang, Jiang, Mao, Han, Cai, and
  Shou}]{anyflow2026}
Gu, Y.; Fang, G.; Jiang, Y.; Mao, W.; Han, S.; Cai, H.; and Shou, M.~Z. 2026.
\newblock {AnyFlow}: Any-Step Video Diffusion Model with On-Policy Flow Map
  Distillation.
\newblock \emph{arXiv preprint arXiv:2605.13724}.
\newblock ECCV 2026.

\bibitem[{Ho, Jain, and Abbeel(2020)}]{ho2020ddpm}
Ho, J.; Jain, A.; and Abbeel, P. 2020.
\newblock Denoising Diffusion Probabilistic Models.
\newblock \emph{arXiv preprint arXiv:2006.11239}.
\newblock NeurIPS 2020.

\bibitem[{Hu et~al.(2024)Hu, Liu, Liu, and Liu}]{adaflow2024}
Hu, X.; Liu, B.; Liu, X.; and Liu, Q. 2024.
\newblock {AdaFlow}: Imitation Learning with Variance-Adaptive Flow-Based
  Policies.
\newblock \emph{arXiv preprint arXiv:2402.04292}.
\newblock NeurIPS 2024.

\bibitem[{Janner et~al.(2022)Janner, Du, Tenenbaum, and
  Levine}]{janner2022diffuser}
Janner, M.; Du, Y.; Tenenbaum, J.~B.; and Levine, S. 2022.
\newblock Planning with Diffusion for Flexible Behavior Synthesis.
\newblock \emph{arXiv preprint arXiv:2205.09991}.
\newblock ICML 2022.

\bibitem[{Jia et~al.(2026)Jia, Li, Chen, An, Hu, Li, Guo, and Yang}]{a2a2026}
Jia, J.; Li, G.; Chen, X.; An, T.; Hu, Y.; Li, J.; Guo, X.; and Yang, J. 2026.
\newblock Action-to-Action Flow Matching.
\newblock \emph{arXiv preprint arXiv:2602.07322}.

\bibitem[{Jing et~al.(2025)Jing, Wang, Liu, Tang, Sun, Yao, Wei, Liu, Lu, and
  Ding}]{moh2025}
Jing, D.; Wang, G.; Liu, J.; Tang, W.; Sun, Z.; Yao, Y.; Wei, Z.; Liu, Y.; Lu,
  Z.; and Ding, M. 2025.
\newblock Mixture of Horizons in Action Chunking.
\newblock \emph{arXiv preprint arXiv:2511.19433}.

\bibitem[{Kim et~al.(2024)Kim, Pertsch, Karamcheti et~al.}]{kim2024openvla}
Kim, M.~J.; Pertsch, K.; Karamcheti, S.; et~al. 2024.
\newblock {OpenVLA}: An Open-Source Vision-Language-Action Model.
\newblock \emph{arXiv preprint arXiv:2406.09246}.
\newblock CoRL 2024.

\bibitem[{Lakshminarayanan, Sharma, and
  Ravindran(2017)}]{lakshminarayanan2017dar}
Lakshminarayanan, A.~S.; Sharma, S.; and Ravindran, B. 2017.
\newblock Dynamic Action Repetition for Deep Reinforcement Learning.
\newblock \emph{AAAI Conference on Artificial Intelligence}.

\bibitem[{Lee et~al.(2024)Lee, Wang, Etukuru, Kim, Shafiullah, and
  Pinto}]{lee2024vqbet}
Lee, S.; Wang, Y.; Etukuru, H.; Kim, H.~J.; Shafiullah, N. M.~M.; and Pinto, L.
  2024.
\newblock Behavior Generation with Latent Actions.
\newblock \emph{arXiv preprint arXiv:2403.03181}.
\newblock ICML 2024.

\bibitem[{Liang et~al.(2026)Liang, Wang, Wang, Wang, Peng, Chen, Chua, and
  Vadakkepat}]{aac2026}
Liang, Y.; Wang, X.; Wang, K.; Wang, S.; Peng, X.; Chen, H.; Chua, D. K.~H.;
  and Vadakkepat, P. 2026.
\newblock Adaptive Action Chunking at Inference-time for Vision-Language-Action
  Models.
\newblock \emph{arXiv preprint arXiv:2604.04161}.
\newblock CVPR 2026.

\bibitem[{Liao et~al.(2025)Liao, Kim, Smith, Agha-mohammadi, and
  Omidshafiei}]{dadp2025}
Liao, A.; Kim, D.-K.; Smith, M.~O.; Agha-mohammadi, A.-a.; and Omidshafiei, S.
  2025.
\newblock Delay-Aware Diffusion Policy: Bridging the Observation-Execution Gap
  in Dynamic Tasks.
\newblock \emph{arXiv preprint arXiv:2512.07697}.

\bibitem[{Lipman et~al.(2023)Lipman, Chen, Ben-Hamu, Nickel, and
  Le}]{lipman2023flowmatching}
Lipman, Y.; Chen, R. T.~Q.; Ben-Hamu, H.; Nickel, M.; and Le, M. 2023.
\newblock Flow Matching for Generative Modeling.
\newblock \emph{arXiv preprint arXiv:2210.02747}.
\newblock ICLR 2023.

\bibitem[{Liu, Gong, and Liu(2023)}]{liu2023rectified}
Liu, X.; Gong, C.; and Liu, Q. 2023.
\newblock Flow Straight and Fast: Learning to Generate and Transfer Data with
  Rectified Flow.
\newblock \emph{arXiv preprint arXiv:2209.03003}.
\newblock ICLR 2023.

\bibitem[{Liu et~al.(2025)Liu, Hamid, Xie, Lee, Du, and Finn}]{bid2025}
Liu, Y.; Hamid, J.~I.; Xie, A.; Lee, Y.; Du, M.; and Finn, C. 2025.
\newblock Bidirectional Decoding: Improving Action Chunking via Guided
  Test-Time Sampling.
\newblock \emph{arXiv preprint arXiv:2408.17355}.
\newblock ICLR 2025.

\bibitem[{Mandlekar et~al.(2021)Mandlekar, Xu, Wong et~al.}]{robomimic2021}
Mandlekar, A.; Xu, D.; Wong, J.; et~al. 2021.
\newblock What Matters in Learning from Offline Human Demonstrations for Robot
  Manipulation.
\newblock \emph{arXiv preprint arXiv:2108.03298}.
\newblock CoRL 2021.

\bibitem[{Nie et~al.(2026)Nie, Li, Zhang, Lao, Liu, Zhang, and
  Huang}]{pace2026}
Nie, J.; Li, J.; Zhang, J.; Lao, J.; Liu, C.; Zhang, T.; and Huang, S. 2026.
\newblock {PACE}: Phase-Aware Chunk Execution for Robot Policies with Action
  Chunking.
\newblock \emph{arXiv preprint arXiv:2606.00537}.

\bibitem[{{Octo Model Team} et~al.(2024){Octo Model Team}, Ghosh, Walke
  et~al.}]{octo2024}
{Octo Model Team}; Ghosh, D.; Walke, H.; et~al. 2024.
\newblock Octo: An Open-Source Generalist Robot Policy.
\newblock \emph{arXiv preprint arXiv:2405.12213}.
\newblock RSS 2024.

\bibitem[{Prasad et~al.(2024)Prasad, Lin, Wu, Zhou, and Bohg}]{cp2024}
Prasad, A.; Lin, K.; Wu, J.; Zhou, L.; and Bohg, J. 2024.
\newblock Consistency Policy: Accelerated Visuomotor Policies via Consistency
  Distillation.
\newblock \emph{arXiv preprint arXiv:2405.07503}.
\newblock RSS 2024.

\bibitem[{Salimans and Ho(2022)}]{salimans2022progressive}
Salimans, T.; and Ho, J. 2022.
\newblock Progressive Distillation for Fast Sampling of Diffusion Models.
\newblock \emph{arXiv preprint arXiv:2202.00512}.
\newblock ICLR 2022.

\bibitem[{Shafiullah et~al.(2022)Shafiullah, Cui, Altanzaya, and
  Pinto}]{shafiullah2022bet}
Shafiullah, N. M.~M.; Cui, Z.~J.; Altanzaya, A.; and Pinto, L. 2022.
\newblock Behavior Transformers: Cloning $k$ Modes with One Stone.
\newblock \emph{arXiv preprint arXiv:2206.11251}.
\newblock NeurIPS 2022.

\bibitem[{Sharma, Lakshminarayanan, and Ravindran(2017)}]{sharma2017figar}
Sharma, S.; Lakshminarayanan, A.~S.; and Ravindran, B. 2017.
\newblock Learning to Repeat: Fine Grained Action Repetition for Deep
  Reinforcement Learning.
\newblock \emph{arXiv preprint arXiv:1702.06054}.
\newblock ICLR 2017.

\bibitem[{So et~al.(2025)So, Lee, Lee, Ok, and Park}]{sgac2025}
So, J.; Lee, C.; Lee, S.; Ok, J.; and Park, E. 2025.
\newblock Improving Generative Behavior Cloning via Self-Guidance and Adaptive
  Chunking.
\newblock \emph{arXiv preprint arXiv:2510.12392}.
\newblock NeurIPS 2025.

\bibitem[{Song et~al.(2023)Song, Dhariwal, Chen, and
  Sutskever}]{song2023consistency}
Song, Y.; Dhariwal, P.; Chen, M.; and Sutskever, I. 2023.
\newblock Consistency Models.
\newblock \emph{arXiv preprint arXiv:2303.01469}.
\newblock ICML 2023.

\bibitem[{Sutton, Precup, and Singh(1999)}]{sutton1999options}
Sutton, R.~S.; Precup, D.; and Singh, S. 1999.
\newblock Between {MDPs} and semi-{MDPs}: A Framework for Temporal Abstraction
  in Reinforcement Learning.
\newblock \emph{Artificial Intelligence}, 112(1-2): 181--211.

\bibitem[{Tao et~al.(2024)Tao, Xiang, Shukla et~al.}]{maniskill2024}
Tao, S.; Xiang, F.; Shukla, A.; et~al. 2024.
\newblock ManiSkill3: GPU Parallelized Robotics Simulation and Rendering for
  Generalizable Embodied AI.
\newblock \emph{arXiv preprint arXiv:2410.00425}.

\bibitem[{Wang et~al.(2026{\natexlab{a}})Wang, Zhang, Yan, Shang, Kompella, and
  Liu}]{remac2026}
Wang, H.; Zhang, G.; Yan, Y.; Shang, Y.; Kompella, R.~R.; and Liu, G.
  2026{\natexlab{a}}.
\newblock Real-Time Robot Execution with Masked Action Chunking.
\newblock \emph{arXiv preprint arXiv:2601.20130}.

\bibitem[{Wang et~al.(2026{\natexlab{b}})Wang, Zhang, Lin, Luo, Wang, Wang, and
  Qi}]{ffdc2026}
Wang, R.; Zhang, Y.; Lin, J.; Luo, K.; Wang, J.; Wang, Z.; and Qi, X.
  2026{\natexlab{b}}.
\newblock When to Trust Imagination: Adaptive Action Execution for World Action
  Models.
\newblock \emph{arXiv preprint arXiv:2605.06222}.

\bibitem[{Wang et~al.(2024)Wang, Li, Mandlekar, Xu, Fan, Narang, Fan, Zhu,
  Balaji, Zhou, Liu, and Zeng}]{onedp2024}
Wang, Z.; Li, Z.; Mandlekar, A.; Xu, Z.; Fan, J.; Narang, Y.; Fan, L.; Zhu, Y.;
  Balaji, Y.; Zhou, M.; Liu, M.-Y.; and Zeng, Y. 2024.
\newblock One-Step Diffusion Policy: Fast Visuomotor Policies via Diffusion
  Distillation.
\newblock \emph{arXiv preprint arXiv:2410.21257}.
\newblock ICML 2025.

\bibitem[{Wilson(1927)}]{wilson1927}
Wilson, E.~B. 1927.
\newblock Probable Inference, the Law of Succession, and Statistical Inference.
\newblock \emph{Journal of the American Statistical Association}, 22(158):
  209--212.

\bibitem[{Zhao et~al.(2023)Zhao, Kumar, Levine, and Finn}]{act2023}
Zhao, T.~Z.; Kumar, V.; Levine, S.; and Finn, C. 2023.
\newblock Learning Fine-Grained Bimanual Manipulation with Low-Cost Hardware.
\newblock \emph{arXiv preprint arXiv:2304.13705}.
\newblock RSS 2023.

\end{thebibliography}
